%% file: main.tex
\documentclass[11pt,a4paper]{article}

\usepackage{cloudrobo}
\usepackage{float}           
\input{brand}

\input{preamble}
\renewcommand{\CloudRoboTitleStyle}{classic}
\definecolor{CloudRoboTitleColor}{HTML}{000000}

\title{CR-LatentTrack: Structured Latent Reasoning for  \\ Embodied Visual Tracking}

\author{
Yuan Tang,
~Kaiwen Zhang,
~Chonglin Sun,
~Haibo Yang\textsuperscript{*}
\\[0.3em]
{\normalfont\small
\textsuperscript{*} Corresponding Author}\\
{\normalfont\small
Huawei Technologies Co., Ltd., CloudRobo Team
}
}
 
\date{}

\renewcommand{\CloudRoboRunningTitle}{CloudRobo Technical Report}

\renewcommand{\CloudRoboAffiliation}{}

\renewcommand{\CloudRoboLinks}{%
  \href{https://www.huaweicloud.com/product/cloudrobo.html}
  {CloudRobo}
  \enspace\textbar\enspace
  \href{https://tangyuan96.github.io/LatentTrack_project_page/}
  {Project page}
}

\begin{document}

\maketitle

\input{figures/tex/first_idea}
\input{sections/abstract}
\input{sections/introduction}

\input{sections/related_work}
\input{sections/method}

\input{sections/data_preparation}

\input{sections/experiments}

\input{sections/limitations}
\input{sections/conclusion}
\FloatBarrier
\input{sections/llm_usage}

\section*{Acknowledgments}
We sincerely thank Wen Cheng and Heng Zhang for their support in arranging computing resources and coordinating the computational infrastructure for this work. We also appreciate their organizational support and assistance in facilitating the smooth progress of this project.

\bibliographystyle{IEEEtran}
\bibliography{reference}

\onecolumn
\input{sections/appendix.tex}

\end{document}

%% file: brand.tex
\renewcommand{\CloudRoboName}{CloudRobo}

\renewcommand{\CloudRoboWordmark}{\CloudRoboName}

\definecolor{CloudRoboAccent}{HTML}{512FD6}
\definecolor{CloudRoboInk}{HTML}{512FD6}
\definecolor{CloudRoboMuted}{HTML}{665F77}
\definecolor{CloudRoboRule}{HTML}{C9BDEF}
\definecolor{CloudRoboTint}{HTML}{F4F1FD}
 
\renewcommand{\CloudRoboWordmarkFont}{\sffamily\bfseries\fontsize{19}{22}\selectfont}

\CloudRoboRepeatLogotrue

%% file: preamble.tex
\usepackage{placeins}
\usepackage{colortbl}
\usepackage{tabularx}
\usepackage{multicol}
\usepackage{multirow}
\usepackage{titletoc}
 

%% file: figures/tex/first_idea.tex

\noindent\begin{minipage}{\textwidth}
 \centering
 \captionsetup{hypcap=false}
  \vspace{-15pt}
 \includegraphics[width=1.0\linewidth]{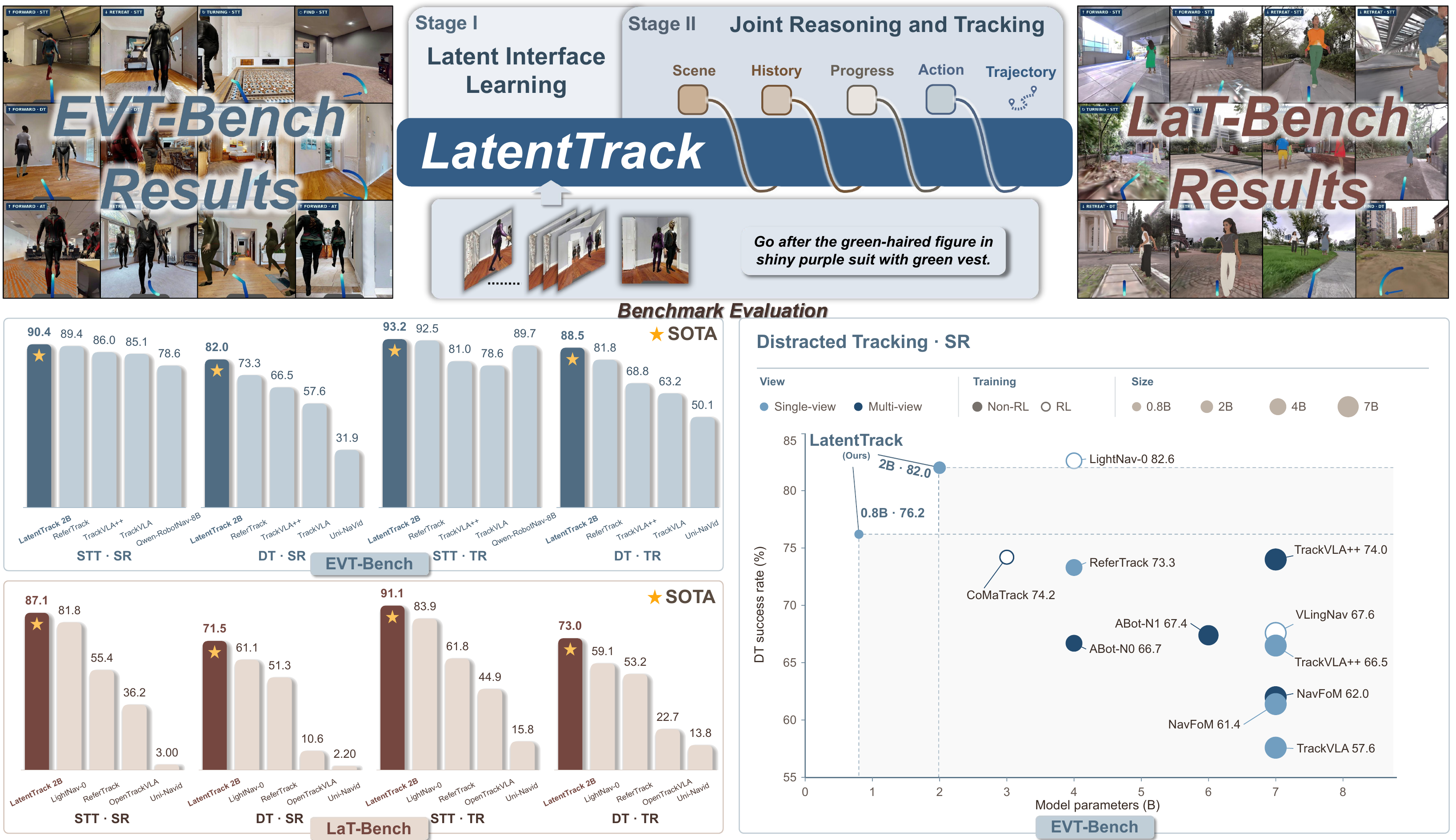}

 \captionof{figure}{\textbf{LatentTrack overview and results.}
 LatentTrack learns four-role latent reasoning in two stages.
On STT \& DT, it achieves SOTA in EVT-Bench TR and LaT-Bench SR \& TR across all methods; its SR on EVT-Bench is SOTA among single-view non-RL methods.
Even at 0.8B, it also outperforms several baselines at least 5× its size.
}
 \label{fig:first_idea}
\end{minipage}\par

\vspace{3pt}

%% file: sections/abstract.tex
\begin{abstract}
In embodied visual tracking (EVT), robots reason over scenes, target history, and actions to follow a language-specified person amid occlusions and distractors.
Textual chain-of-thought (CoT) supports such reasoning at a decoding cost; compact localization or target-selection outputs lack intermediate semantic supervision.
We present LatentTrack, a structured latent CoT framework that represents scene analysis, history summary, tracking progress, and action reasoning with four role-specific latents.
Given a target description and RGB observations, LatentTrack sequentially predicts and feeds back latents to generate trajectories without intermediate text.
To train the model, we propose a two-stage strategy that learns a latent read/write interface before jointly optimizing role-wise semantic alignment and trajectory prediction with CoT supervision.
We further introduce LaT-Bench, built from 3DGS reconstructions to evaluate tracking capabilities in real outdoor scenes.
With monocular input, LatentTrack achieves SOTA tracking rates (TR) on   indoor benchmark EVT-Bench and SOTA success rates (SR) and TR on outdoor benchmark LaT-Bench.
Even with a 0.8B backbone, LatentTrack surpasses several 4B--8B baselines in SR and TR on both benchmarks.
\end{abstract}

%% file: sections/introduction.tex
\section{Introduction}
\label{sec:introduction}

Embodied visual tracking (EVT) requires a robot to continuously follow a language-specified person in dynamic environments.
Occlusions and crossing pedestrians make target association depend on historical cues, while motion decisions must account for the currently traversable space.
For example, when the target temporarily disappears, the robot must use the last visible cues to select a search direction and plan a feasible path through the scene.

To connect target understanding with motion decisions, TrackVLA~\cite{trackvla} jointly learns target recognition and trajectory prediction in a unified vision-language-action policy.
Recent methods further guide action prediction with textual chain-of-thought (CoT)~\cite{abotn1,vlingnav} or compact spatial and target-selection outputs~\cite{trackvlapp,refertrack,lightnav0}.
Of these, textual CoT requires token-by-token decoding, whereas supervision of compact outputs primarily constrains target location, identity selection, or motion intent.
Such output supervision does not explicitly specify the scene analysis, historical reasoning, or action reasoning behind a tracking decision.
This motivates the question:
\textbf{How can we build a compact, semantically supervised reasoning chain for tracking?}

To address this question, we introduce LatentTrack, a structured latent CoT framework for embodied visual tracking (Fig.~\ref{fig:first_idea}).
Given a target description and RGB observations, the VLM sequentially predicts four latents representing Scene Analysis, History Summary, Tracking Progress, and Action Reasoning.
Each latent receives semantic supervision from its corresponding CoT text during training.
Following continuous latent reasoning~\cite{coconut,laravla}, each predicted latent is fed back as the next VLM input, conditioning subsequent steps on earlier predictions.
After processing the final Action Reasoning latent, LatentTrack predicts a trajectory without intermediate text decoding.

Learning this reasoning chain requires LatentTrack to both predict and use semantic latents.
We therefore design a two-stage training strategy with frame-level CoT supervision.
Stage~I establishes a latent read/write interface:
the model learns to use latent inputs for text reconstruction and visual question answering, and to predict latents aligned with semantic targets.
In Stage~II, we fix the learned semantic target space and jointly optimize role-wise alignment and trajectory prediction along a reasoning chain that feeds back the model's own predicted latents.

To assess tracking in outdoor environments, we introduce LaT-Bench, a high-fidelity  outdoor person-following benchmark.
Built from 3D Gaussian Splatting (3DGS)~\cite{kerbl2023gaussians} reconstructions of real outdoor scenes, LaT-Bench contains 1,530 evaluation episodes:
793 for single-target tracking (STT) and 737 for distracted tracking (DT).
DT episodes add distractors to STT settings while preserving target trajectories and initial robot poses.
The paired tasks assess target identification and sustained tracking during pedestrian encounters and path crossings.
LaT-Bench is used only for evaluation, not LatentTrack training.

We evaluate LatentTrack with 0.8B and 2B VLM backbones on EVT-Bench and LaT-Bench. Both variants use monocular observations and are trained without reinforcement learning (RL).
LatentTrack achieves state-of-the-art (SOTA) tracking rates (TR) across STT, DT, and ambiguity tracking (AT) on EVT-Bench.
On LaT-Bench, it achieves SOTA zero-shot success rates (SR) on both tasks and exceeds RL-trained LightNav-0 on DT by 10.4\% in SR and 13.9\% in TR.
On both benchmarks, the 0.8B variant outperforms several 4B--8B baselines (5--10$\times$ its size) in SR and TR.
It also achieves the highest TR on LaT-Bench, reaching 96.0\% on STT and 86.9\% on DT.
The contributions of this work can be summarized as follows:
\begin{itemize}
 \item We propose LatentTrack, a structured latent CoT framework that sequentially predicts and feeds back four role-specific CoT latents, linking visual understanding to trajectory generation without intermediate text decoding.
 \item We design a two-stage training strategy that learns a latent read/write interface under CoT supervision in Stage~I, then jointly optimizes role-wise semantic alignment and trajectory prediction through latent feedback in Stage~II.
 \item We introduce LaT-Bench, a high-fidelity outdoor benchmark built from 3DGS reconstructions to evaluate sustained target tracking and robustness to distractors.
 \item We conduct extensive evaluations, demonstrating SOTA TR on EVT-Bench and SOTA SR and TR on LaT-Bench. LatentTrack also outperforms several 4B--8B baselines in both metrics, even with a 0.8B backbone.
\end{itemize}

%% file: sections/related_work.tex
\section{Related Work}
\label{sec:related_work}

\paragraph{Embodied Visual Tracking.}
Embodied Visual Tracking (EVT) requires agents to continuously follow a specified target using visual feedback.
Related approaches span language grounding and target specification~\cite{wu2026hievt,xie2026uss,peng2026lovon}, visual servoing and mask-based control~\cite{ibvs,evtoffline2024}, and adapted navigation policies~\cite{poliformer}.
Tracking control further incorporates temporal modeling and embodiment adaptation~\cite{wu2026adatracker,zhang2026uavtrackvla,ren2026cosflyvla}.
To handle occlusions, methods further emphasize visibility preservation and target reacquisition~\cite{sun2026oavat,wen2026vpevt,cstwm}.
At the policy level, TrackVLA~\cite{trackvla} jointly learns target recognition and trajectory prediction.
Beyond tracking-specific policies, unified models combine person following with other navigation tasks~\cite{uninavid,navfom,abotn0,qwenrobotnav}.
Alongside policy design, robust training uses multi-agent adversarial learning~\cite{comatrack,distractionrobust2021} and staged multimodal learning with expert data aggregation~\cite{vlxgo}.
Other methods connect target understanding to trajectory prediction through intermediate reasoning.
ABot-N1~\cite{abotn1} and VLingNav~\cite{vlingnav} use language CoT, while TrackVLA++~\cite{trackvlapp}, ReferTrack~\cite{refertrack}, and LightNav-0~\cite{lightnav0} use polar coordinates, person indices, and dual-channel pointing, respectively.
Language CoT requires token-by-token decoding, while compact outputs directly supervise target location, identity selection, or motion intent.
LatentTrack instead learns a latent CoT with role-wise semantic supervision.
Sequential latent feedback guides trajectory prediction without intermediate text decoding.

\paragraph{Latent Reasoning and Semantic Supervision.}
Explicit chain-of-thought (CoT) represents intermediate reasoning steps as text~\cite{wei2022cot,wang2022self,zhou2022least,yao2023tree}.
Latent reasoning instead propagates continuous hidden states~\cite{coconut}.
Subsequent work explores latent--text mode switching~\cite{switch2026,hybridagents2026} and self-distillation~\cite{codi}.
Beyond state propagation, methods learn or inspect intermediate semantics through text reconstruction~\cite{simcot,colt,heima2025,selr2026}, sentence-embedding prediction~\cite{hwang2025latent}, and prototype-based process alignment~\cite{pmps2026}.
These ideas also support visual reasoning~\cite{lantern2026} and multimodal retrieval~\cite{plume2026}.
In robotics, latent states support future-state prediction and action learning for manipulation~\cite{laravla,fastthinkact,last0}.
In navigation and tracking, future observations supervise latent memory~\cite{latentpilot}, while predicted target observations guide candidate-action evaluation~\cite{cstwm,liu2026navforesee}.
For EVT, LatentTrack links target history and scene context through four role latents.
After latent read/write pretraining, it jointly aligns predicted role latents with fixed text-derived targets and learns trajectories through latent feedback.

\input{figures/tex/latenttrack_architecture}
\paragraph{Embodied Simulation and Tracking Data Generation.}
Habitat~\cite{habitat2019} supports embodied navigation, while Habitat 3.0~\cite{habitat3} adds dynamic human--robot interaction.
EVT-Bench~\cite{trackvla} builds on Habitat 3.0 for language-conditioned person-following data and evaluation.
However, photorealistic mesh assets remain costly to construct at scale~\cite{habitatgs}.
As an alternative, 3D Gaussian Splatting (3DGS)~\cite{kerbl2023gaussians} offers high-fidelity novel-view synthesis and real-time rendering.
EmbodiedSplat~\cite{embodiedsplat} adapts navigation policies using 3DGS-derived meshes from mobile captures, while Habitat-GS~\cite{habitatgs} renders Gaussian scenes and dynamic avatars within Habitat.
Building on Habitat-GS, we construct LaT-Bench to evaluate language-conditioned person following in 3DGS reconstructions of real outdoor scenes.
It combines high-fidelity observations with geometrically plausible pedestrian interactions to evaluate target identification and sustained tracking under distractors.

%% file: figures/tex/latenttrack_architecture.tex
\begin{figure*}[t]
 \centering
 \includegraphics[width=\textwidth]{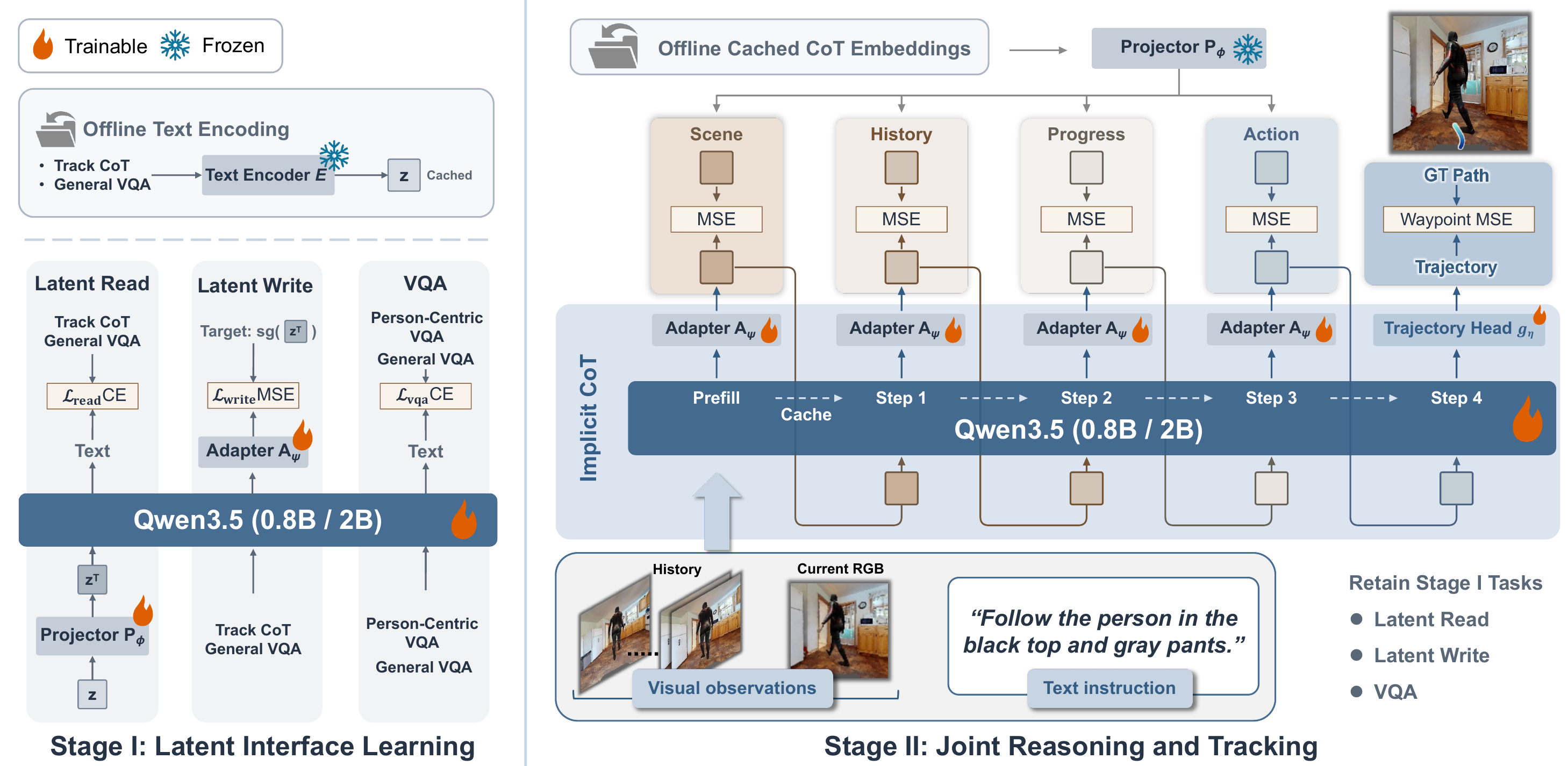}
 
 \caption{\textbf{LatentTrack architecture and two-stage training.}
 \textbf{(a) Stage~I} learns a latent read/write interface:
 The VLM decodes a text-derived latent into its source text.
 For VQA, it combines an image with a question latent to generate answer text.
 Writing predicts text latents or latent answers to image--question pairs, aligning both with stop-gradient targets.
 \textbf{(b) Stage~II} freezes the projector $P_\phi$ and jointly optimizes S-H-P-A semantic alignment and trajectory prediction.
 Predicted latents are fed back into the VLM.
 The trajectory head decodes the final hidden state.
 Gradients flow through predicted latents and caches.
 Stage~II also retains latent read/write and VQA supervision.}
 \label{fig:latenttrack-architecture}
 
\end{figure*}

%% file: sections/method.tex

\section{Method}
\label{sec:method}

\subsection{Task Formulation}
\label{sec:Task_for}
At time $t$, the embodied visual tracking policy $\pi$ predicts a tracking trajectory $\mathcal W_t=\pi(u,\mathcal O_t)$ from a target description $u$ and egocentric RGB observations $\mathcal O_t$.
Each waypoint $\mathbf w_{t,i}$ specifies planar position and yaw in the current robot frame.
The goal is to maintain an appropriate following distance and target visibility while avoiding collisions.

\subsection{LatentTrack}
\label{sec:latenttrack}

Meeting this tracking objective requires historical cues for target association through occlusions and pedestrian crossings, alongside current traversability for motion planning.
As shown in Fig.~\ref{fig:latenttrack-architecture}, LatentTrack generates a tracking trajectory from the target description and past and current RGB observations using a structured latent CoT.
The VLM sequentially predicts and feeds back four role latents:
Scene Analysis, History Summary, Tracking Progress, and Action Reasoning.
Each latent receives semantic supervision from its paired CoT text, while online inference requires no intermediate text generation.
Our two-stage training first establishes a latent read/write interface, then jointly optimizes latent reasoning and tracking trajectory prediction.

\subsubsection{Structured Latent CoT Architecture}
\label{sec:latenttrack-architecture}

The observations $\mathcal O_t$ comprise sampled historical images and the current image.
Historical images provide temporal evidence for target motion and identity association, while the current image captures the scene for the present decision.
Using Qwen-3.5 (0.8B / 2B)~\cite{qwen35} as the VLM, we form the visual-language prefix $\mathbf X_t=\operatorname{Pack}(V(\mathcal O_t),\operatorname{Emb}(u))$.
$V$ denotes the visual encoder and merger, and $\operatorname{Emb}$ the text embedding layer.
$\operatorname{Pack}$ combines these embeddings with fixed task prompts using the native chat template, preserving image order.
Following~\cite{qwenrobotnav}, we first sample historical frames, then distribute a visual-token budget across them to control input length.
See the Appendix for details.

\paragraph{Semantic Roles.}
We construct a structured reasoning chain from four latents with explicit semantic roles, ordered as $\mathcal R=(S,H,P,A)$.
Scene Analysis ($S$) describes current visibility, traversable space, and occlusion and interference among people;
History Summary ($H$) summarizes target motion, key turns, and last visible cues;
Tracking Progress ($P$) represents target identity confirmation, visibility, and relative bearing and distance;
Action Reasoning ($A$) integrates scene, history, and target state to explain motion choices and intended actions.
This sequence connects scene and historical evidence, target assessment, and action reasoning to guide trajectory prediction.
Each latent is semantically supervised by its paired CoT text (Sec.~\ref{sec:frame_level_cot}).

\input{figures/tex/two_stages_data_pic}
\paragraph{Latent Reasoning and Trajectory Prediction.}
Inspired by continuous latent reasoning~\cite{coconut}, we feed each predicted latent back as the next input embedding to the VLM decoder $F_\theta$ to recursively generate subsequent latents.
The continuous-input MLP adapter $A_\psi$ maps VLM output hidden states to the input token embedding space, adapting their distribution for latent feedback.
Shared across all four reasoning steps, it preserves the VLM hidden dimension $d$.
Let $\mathbf h_j\in\mathbb R^d$ denote the output hidden state at a step and $\mathcal C_j$ the cache state updated within the current decision.
The model first encodes the visual-language prefix, then sequentially predicts and feeds back the four role latents:
\begin{equation}
 \begin{aligned}
  (\mathcal C_0,\mathbf h_0)
   &=F_\theta(\varnothing,\mathbf X_t),\\[2pt]
  \mathbf z_{S}
   &=A_\psi(\mathbf h_0),\quad
  (\mathcal C_1,\mathbf h_1)
   =F_\theta(\mathcal C_0,\mathbf z_{S}),\\[2pt]
  \mathbf z_{H}
   &=A_\psi(\mathbf h_1),\quad
  (\mathcal C_2,\mathbf h_2)
   =F_\theta(\mathcal C_1,\mathbf z_{H}),\\[2pt]
  \mathbf z_{P}
   &=A_\psi(\mathbf h_2),\quad
  (\mathcal C_3,\mathbf h_3)
   =F_\theta(\mathcal C_2,\mathbf z_{P}),\\[2pt]
  \mathbf z_{A}
   &=A_\psi(\mathbf h_3),\quad
  (\mathcal C_4,\mathbf h_4)
   =F_\theta(\mathcal C_3,\mathbf z_{A}).
 \end{aligned}
 \label{eq:latenttrack-chain}
\end{equation}
Here, $\varnothing$ denotes an empty initial cache, and $\mathbf h_0$ is the final prefix hidden state.
The cache preserves context from the prefix and prior latent inputs across reasoning steps.
Each latent receives role-specific semantic supervision and serves as input to subsequent reasoning.
After the VLM reads the final latent $\mathbf z_A$, the MLP trajectory head $g_\eta$ maps the resulting $\mathbf h_4$ to a tracking trajectory:
\begin{equation}
 \mathcal W
 =\operatorname{reshape}_{N\times4}
   \bigl(g_\eta(\mathbf h_4)\bigr),
 \qquad N=8.
 \label{eq:pannav-trajectory-readout}
\end{equation}
Each waypoint $\mathbf w_i=(x_i,y_i,c_i,s_i)$ encodes planar position $(x_i,y_i)$ in meters and yaw via predicted cosine and sine $(c_i,s_i)$, all in the current robot frame.

\input{figures/tex/cot}
\subsubsection{Two-Stage Training Strategy}
\label{sec:latenttrack-training}

\paragraph{Stage I: Latent Interface Learning.}
Latent feedback requires the VLM to both consume and generate latents.
We learn this interface through latent reading and writing with four-role CoT and general VQA data.
A frozen text semantic encoder $E$~\cite{qwen3embedding} and a trainable projector $P_\phi$ convert text $\mathsf T$ into a latent $\mathbf z^T$, used as a reading input or writing target:
\begin{equation}
 \mathbf z=E(\mathsf T),\qquad
 \mathbf z^T=P_\phi(\mathbf z)\in\mathbb R^d.
 \label{eq:latenttrack-text-target}
\end{equation}
CoT reading and writing operate on individual roles in Stage~I;
the full $S\!\rightarrow\!H\!\rightarrow\!P\!\rightarrow\!A$ chain is jointly trained with trajectory prediction in Stage~II.

Latent reading trains the VLM to generate text from latent inputs.
For text reconstruction, the VLM recovers the source CoT role text, question, or answer from $\mathbf z^T$.
For visual question answering, it generates answer text from images and a question latent.
Both use the standard cross-entropy loss with target text $y$:
\begin{equation}
 \mathcal L_{\mathrm{read}}
 =\operatorname{CE}\!\left(
   p_\theta(\cdot\mid\mathbf z^T,\mathcal X),y\right).
 \label{eq:latenttrack-ce}
\end{equation}
$\mathcal X$ contains task prompts. For VQA, it also includes images.

Latent writing trains the VLM to generate semantic latents.
For text inputs, it predicts a latent representing the CoT role text, question, or answer.
For visual question answering, it predicts an answer latent from images and question text.
The adapter $A_\psi$ maps the response prefix's final hidden state $\mathbf h$ to a latent supervised by $\mathbf z^T$:
\begin{equation}
 \mathcal L_{\mathrm{write}}
 =\operatorname{MSE}\!\left(
   A_\psi(\mathbf h),\operatorname{sg}(\mathbf z^T)\right).
 \label{eq:latenttrack-write}
\end{equation}
Here, $\operatorname{sg}$ denotes stop-gradient.
Reading updates the VLM decoder $F_\theta$ and projector $P_\phi$, while writing updates $F_\theta$ and adapter $A_\psi$.
General VQA data and Person-Centric VQA (PC-VQA) data provide additional text cross-entropy supervision $\mathcal L_{\mathrm{vqa}}$ for $F_\theta$.
The overall Stage~I objective is:
\begin{equation}
 \mathcal L_{\mathrm{stage1}}
 =\mathcal L_{\mathrm{read}}+\mathcal L_{\mathrm{write}}
  +\mathcal L_{\mathrm{vqa}}.
 \label{eq:latenttrack-stage1-loss}
\end{equation}

\paragraph{Stage II: Joint Reasoning and Tracking.}
Stage~II inherits the VLM $F_\theta$, projector $P_\phi$, and adapter $A_\psi$ from Stage~I, freezing $P_\phi$ to preserve the semantic target space and jointly training $F_\theta$, $A_\psi$, and the trajectory head $g_\eta$.
Following Eq.~\eqref{eq:latenttrack-chain}, the VLM generates the $S\!\rightarrow\!H\!\rightarrow\!P\!\rightarrow\!A$ latent chain from the visual-language prefix, feeding back each predicted latent.
Each role latent $\mathbf z_r$ is aligned with the target $\mathbf z_r^T=P_\phi(E(\mathsf T_r))$ derived from its CoT text $\mathsf T_r$:
\begin{equation}
 \mathcal L_{\mathrm{latent}}
 =\frac{1}{4}\sum_{r\in\mathcal R}
   \operatorname{MSE}\!\left(
   \mathbf z_{r},\operatorname{sg}(\mathbf z_r^T)\right).
 \label{eq:latenttrack-latent-loss}
\end{equation}
These text-derived latents serve only as alignment targets.

For $\mathcal W$ in Eq.~\eqref{eq:pannav-trajectory-readout}, we supervise its position and heading components $\mathbf p$ and $\mathbf q$ against ground truth $\mathbf p^{\mathrm{gt}}$ and $\mathbf q^{\mathrm{gt}}$:
\begin{equation}
 \mathcal L_{\mathrm{traj}}
 =\operatorname{MSE}(\mathbf p,\mathbf p^{\mathrm{gt}})
  +\operatorname{MSE}(\mathbf q,\mathbf q^{\mathrm{gt}}).
 \label{eq:latenttrack-trajectory-loss}
\end{equation}
The navigation objective combines semantic alignment and trajectory supervision:
\begin{equation}
 \mathcal L_{\mathrm{nav}}
 =\mathcal L_{\mathrm{latent}}
  +\lambda_{\mathrm{traj}}\mathcal L_{\mathrm{traj}}.
 \label{eq:latenttrack-nav-loss}
\end{equation}
We set $\lambda_{\mathrm{traj}}=10$ and keep latent feedback and cache updates differentiable.
Alignment gradients reach each latent and its predecessors, while trajectory gradients propagate through the full chain.
Stage~II retains latent read/write and VQA supervision from Stage~I, yielding the objective:
\begin{equation}
 \mathcal L_{\mathrm{stage2}}
 =\mathcal L_{\mathrm{nav}}+\mathcal L_{\mathrm{read}}
  +\mathcal L_{\mathrm{write}}+\mathcal L_{\mathrm{vqa}}.
 \label{eq:latenttrack-stage2-loss}
\end{equation}

At inference, LatentTrack follows the same latent chain as navigation training, using only the VLM, adapter, and trajectory head.
RGB history is retained across navigation steps, while role latents and the cache are rebuilt for each new observation.
The model updates its tracking trajectory with new observations for closed-loop person following.

%% file: figures/tex/two_stages_data_pic.tex
\begin{figure}[t]
 \centering
 
 \includegraphics[width=0.85\columnwidth]{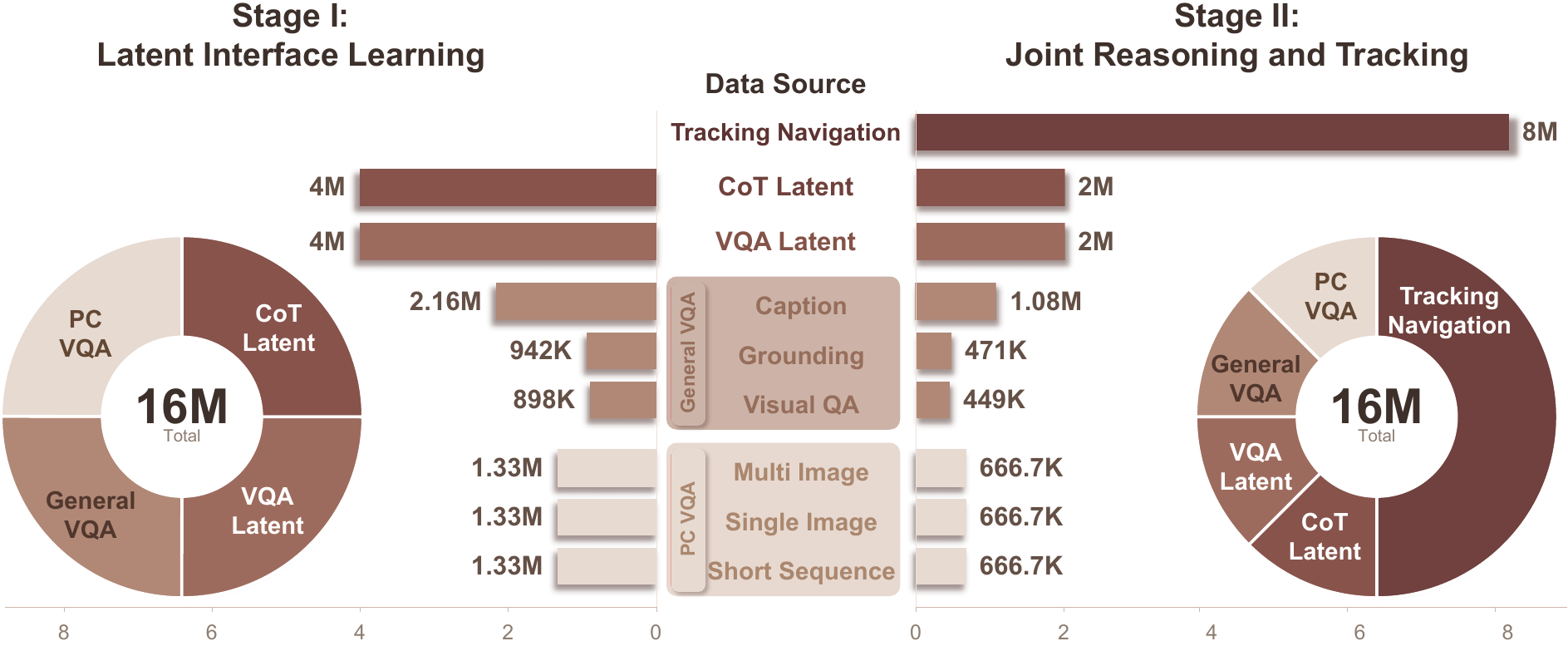}
 \caption{\textbf{Data composition of LatentTrack's two-stage training.}
 Stage~I (left) combines latent read/write and VQA tasks; Stage~II (right) retains  stage~I tasks and adds navigation data.
}
 \label{fig:two_stage_data_composition}
\end{figure}

%% file: figures/tex/cot.tex
\begin{figure*}[!t]
 \centering
 \includegraphics[width=\textwidth]{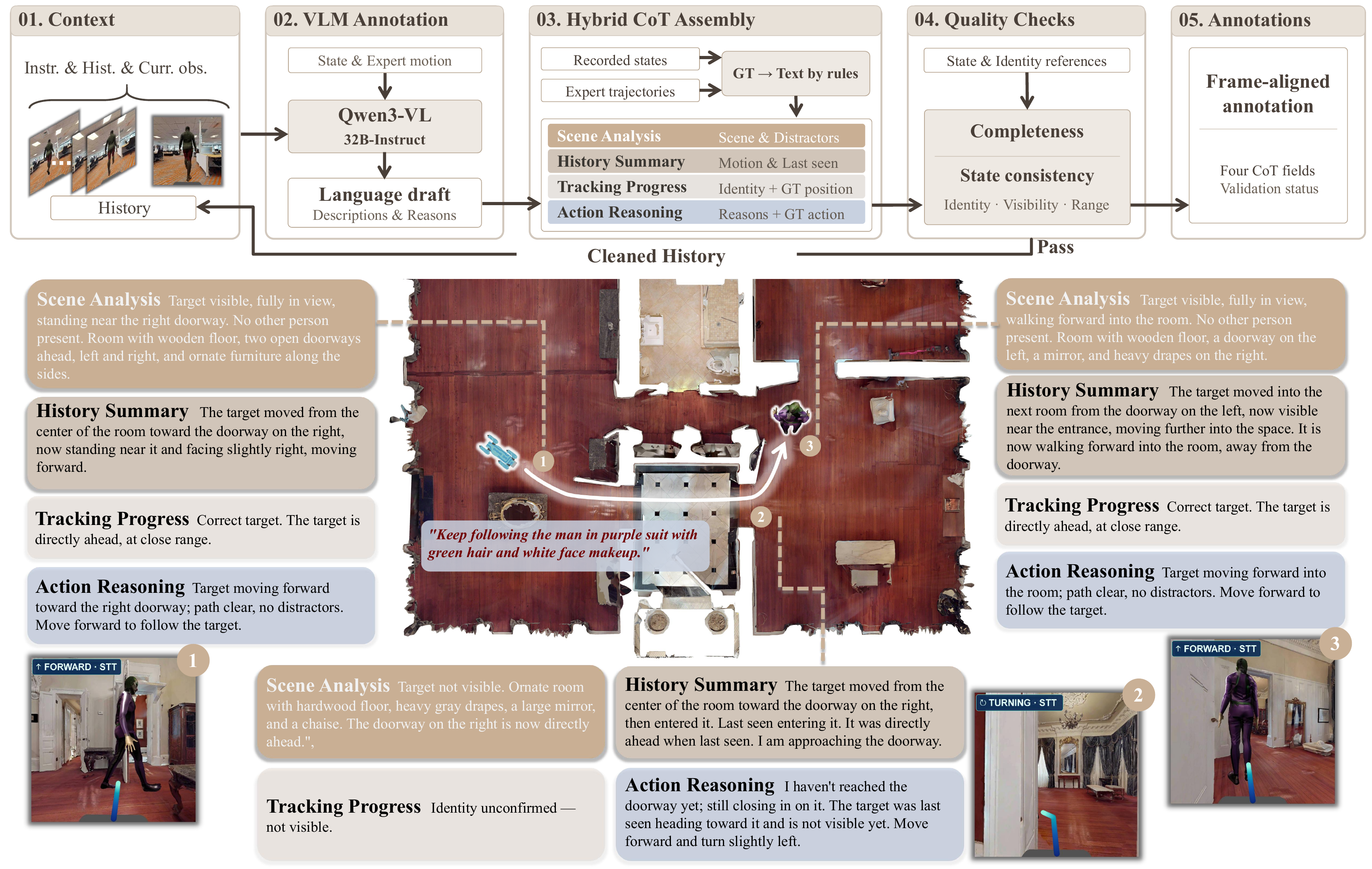}

 \caption{\textbf{Tracking CoT generation and a temporal example.}
 \textbf{Top:} the CoT generation pipeline combines VLM drafts with rule-based text from recorded states and expert trajectories, followed by quality checks.
 \textbf{Bottom:} an STT example pairs observations with four-role annotations as the target disappears and reappears.}
 \label{fig:temporal_cot_annotations}

\end{figure*}

%% file: sections/data_preparation.tex
\section{Data and Benchmark}
\label{sec:data_preparation}

Figure~\ref{fig:two_stage_data_composition} summarizes our training data.
Stage~I learns latent reading and writing from CoT and general VQA data, with additional general VQA and PC-VQA supervision.
Stage~II retains these tasks and adds the navigation data described below.
LaT-Bench is used only to assess outdoor generalization.

\subsection{Tracking Data Collection}
\label{sec:tracking_data_collection}
\label{sec:training_data_composition}

We follow the EVT-Bench~\cite{trackvla} task definitions for Single-Target Tracking (STT), Distracted Tracking (DT), and Ambiguity Tracking (AT), and collect our own navigation training data in Habitat~\cite{habitat3}.
We vary initial robot and person poses, target paths, and pedestrian interactions to cover forward following, close-range retreat, turning, and search during temporary target disappearance.
We draw $8$M navigation training samples: $2$M STT, $4$M DT, and $2$M AT.
Collection details are provided in the Appendix.

\subsection{Chain-of-Thought Data Generation}
\label{sec:frame_level_cot}

We complement trajectory supervision with a four-role CoT annotation for each observation frame.
Together, the four annotation fields capture target motion, identity continuity, and changes in visibility during person following.
Each text segment provides semantic supervision for its paired role latent (Sec.~\ref{sec:latenttrack-architecture}).

Figure~\ref{fig:temporal_cot_annotations} illustrates the CoT annotation pipeline.
Qwen3-VL-32B-Instruct~\cite{qwen3vl} drafts the four role texts sequentially from the target description, current and past images, and a rolling history summary.
For visible targets, recorded robot and target poses provide relative bearing and distance for Tracking Progress.
Action Reasoning pairs VLM rationales with rule-based action sentences from expert paths and motion modes, aligning text with trajectory supervision.
Annotations undergo completeness and consistency checks against identity, visibility, and distance references.
Only validated summaries are passed forward, preserving motion and last visible cues for search when targets disappear.
More details can be found in the Appendix.

\begin{figure}[t]
  \centering
  \begin{minipage}[t]{0.49\linewidth}
    \vspace{0pt}
    \centering
    \input{figures/tex/vqa_all}
  \end{minipage}\hfill
  \begin{minipage}[t]{0.49\linewidth}
    \vspace{0pt}
    \centering
    \input{figures/tex/lat_bench}
  \end{minipage}
\end{figure}

\subsection{Person-Centric VQA Data}
\label{sec:vqa_data}

We construct Person-Centric VQA data (PC-VQA)   to strengthen target identification and identity association during person following.
Figure~\ref{fig:pc-vqa-overview} summarizes the data composition and illustrates representative tasks.
We composite multiple views of identity-labeled individuals onto diverse backgrounds, varying each person’s position, scale, and visibility.
Questions and answers are generated automatically from identity labels, appearance descriptions, and compositing records.

Single-image tasks cover person description, counting, language grounding, target absence and visibility, and referential ambiguity.
Multi-image tasks use reference person boxes and historical images to supervise cross-image identity matching, target localization, and disambiguation.
Short-sequence tasks use ordered composite images to depict crossings, entry and exit, and disappearance and reappearance, supervising identity continuity and state changes.
For more details, please refer to the Appendix.

\subsection{LaT-Bench}
\label{sec:gs-data}

To evaluate outdoor tracking and narrow the sim-to-real visual gap, we build LaT-Bench on Habitat-GS~\cite{habitatgs}.
It combines 3DGS reconstructions of real outdoor scenes with animated Gaussian avatars for high-fidelity person-following evaluation.
Figure~\ref{fig:lat-bench-overview} summarizes benchmark statistics and representative task examples.

\input{tables/exp1}

We plan paths on a NavMesh and generate full-body human motion.
Motion sequences are screened for navigability, speed, and obstacle conflicts.
Clothing recoloring diversifies avatar appearances, with each color variant counted as a distinct avatar.
Each target is specified by a natural-language appearance description.

LaT-Bench supports STT and DT evaluation~\cite{trackvla}.
We construct DT episodes by adding one to four distractors to STT episodes while preserving the target trajectory, language instruction, initial robot pose, and reference duration.
Distractor paths cover close encounters and crossings;
candidates are screened for geometric conflicts with the target and other distractors.
The evaluation suite spans $15$ outdoor scenes and $8$ visually distinct target avatars, with $1{,}530$ evaluation episodes: $793$ STT and $737$ DT.
Paired STT--DT comparisons on the $737$   source episodes assess how added distractors affect target identification and sustained following.
Benchmark   details are provided in the Appendix.

%% file: figures/tex/vqa_all.tex
\includegraphics[width=\linewidth]{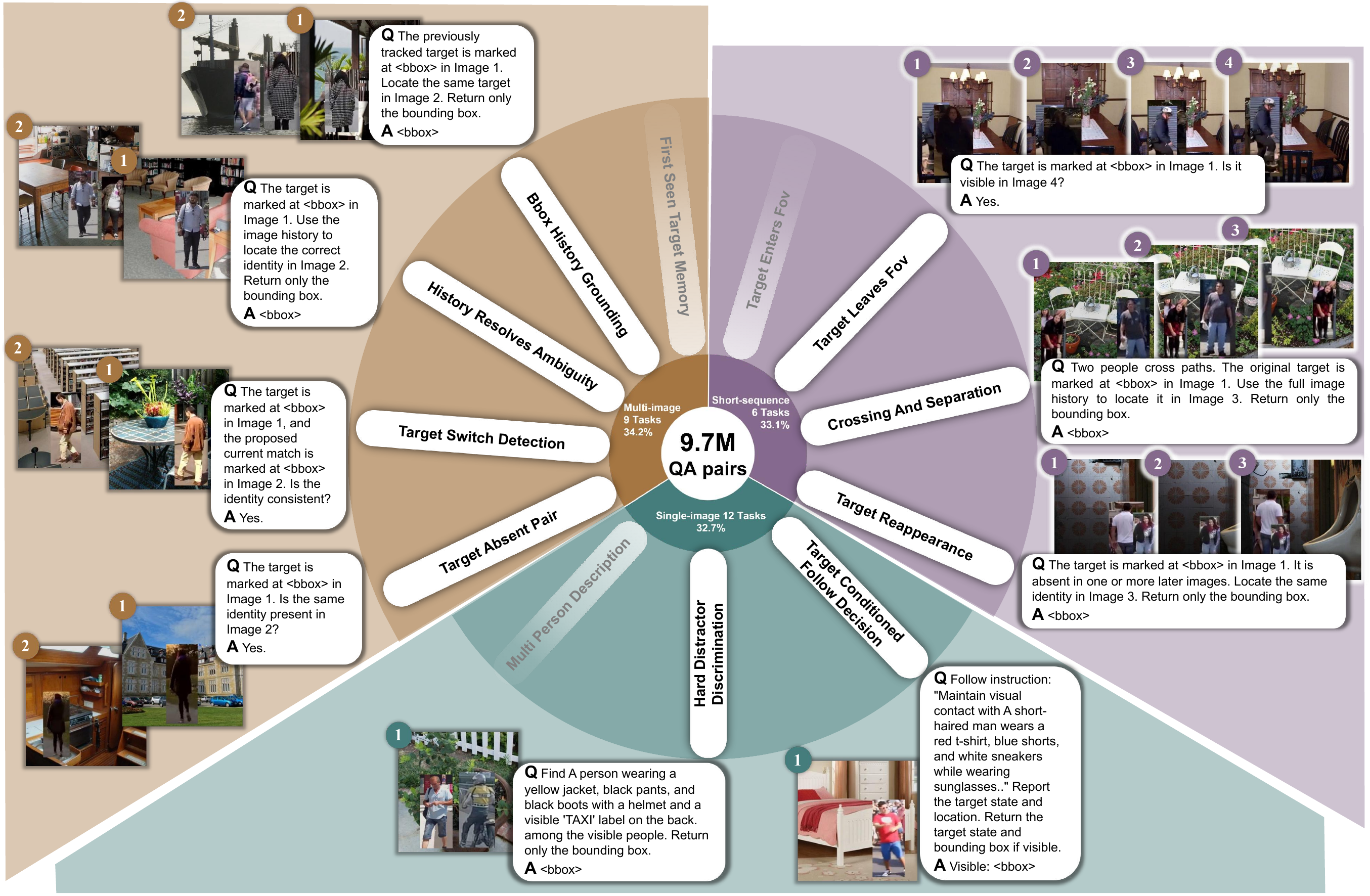}
\caption{\textbf{PC-VQA overview.} Data composition and example QA pairs for single-image, multi-image, and short-sequence tasks.}
\label{fig:pc-vqa-overview}

%% file: figures/tex/lat_bench.tex
\includegraphics[width=\linewidth]{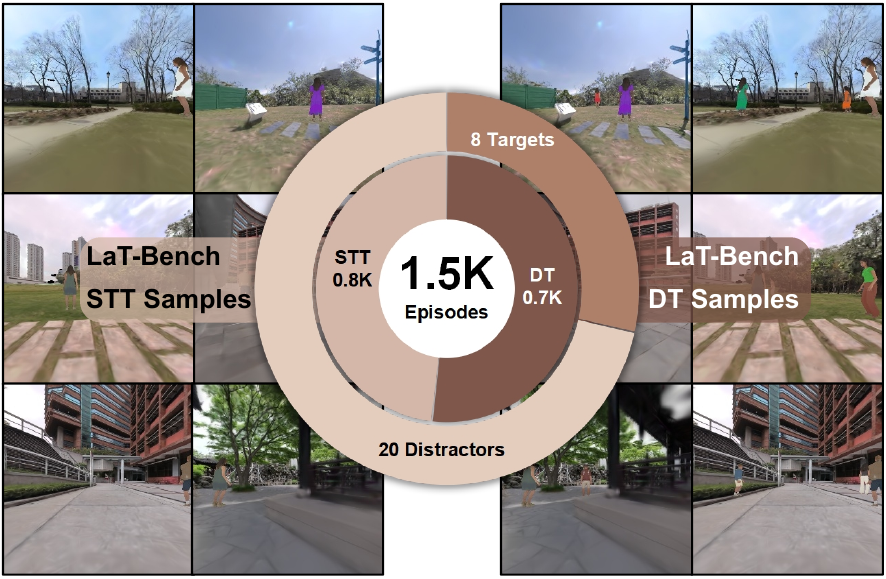}
\caption{\textbf{LaT-Bench overview.} The figure shows the numbers of STT/DT evaluation episodes, target avatars, and distractors.}
\label{fig:lat-bench-overview}

%% file: tables/exp1.tex
\begin{table*}[!t]
 \vspace*{6pt}
 \centering
 \centering
 \setlength{\belowcaptionskip}{8pt}
 \caption{\textbf{Performance on EVT-Bench (\%).}
 Bold and underlined values mark the best and second-best results among monocular methods trained without RL; gray text denotes RL methods. 
 $\dagger$ denotes the GroundingDINO~\cite{liu2024grounding} pipeline.}
 \vspace{-5pt}
 \label{tab:evt-main-results}
 \definecolor{evtOurs}{HTML}{EAD8CA}
\definecolor{evtOurs_08b}{HTML}{F5ECE5}
 \definecolor{evtRL}{HTML}{666666}
 \newcommand{\evtrl}[1]{\textcolor{evtRL}{#1}}
 \newcommand{\evtdashline}{\noalign{\vskip 2pt
  \hbox to \textwidth{\color{evtRL}\leaders\hbox{\rule{4pt}{0.4pt}\hskip 3pt}\hfill}
  \vskip 2pt}}
 \newcommand{\evtbest}[1]{\textbf{#1}}
 \newcommand{\evtsecond}[1]{\underline{#1}}
 \footnotesize
 \setlength{\tabcolsep}{5pt}
 \renewcommand{\arraystretch}{1}
 \begin{tabularx}{\textwidth}{l>{\raggedleft\arraybackslash}X*{10}{>{\centering\arraybackslash}X}}
  \toprule
  \multirow{2}{*}{\textbf{Method}} & \multirow{2}{*}{\textbf{Size}} & \multirow{2}{*}{\textbf{RL}} & \multicolumn{3}{c}{\textbf{STT}} & \multicolumn{3}{c}{\textbf{DT}} & \multicolumn{3}{c}{\textbf{AT}} \\
  \cmidrule(lr){4-6}\cmidrule(lr){7-9}\cmidrule(lr){10-12}
   & & & SR$\uparrow$ & TR$\uparrow$ & CR$\downarrow$ & SR$\uparrow$ & TR$\uparrow$ & CR$\downarrow$ & SR$\uparrow$ & TR$\uparrow$ & CR$\downarrow$ \\
  \midrule
  \multicolumn{12}{l}{\textit{Multi-view methods}} \\
  \midrule
  \evtrl{CoMaTrack~\cite{comatrack}} & \evtrl{3B} & \evtrl{$\checkmark$} & \evtrl{92.1} & \evtrl{90.3} & \evtrl{0.90} & \evtrl{74.2} & \evtrl{80.5} & \evtrl{2.10} & \evtrl{57.5} & \evtrl{73.4} & \evtrl{12.0} \\
  ABot-N0~\cite{abotn0} & 4B & & 86.9 & 87.6 & 8.54 & 66.7 & 75.4 & 11.6 & 67.3 & 79.5 & 7.05 \\
  ABot-N1~\cite{abotn1} & 6B & & 90.1 & 89.8 & 4.27 & 67.4 & 84.4 & 17.9 & 70.0 & 87.8 & 17.9 \\
  ABot-N1$^{\dagger}$~\cite{abotn1} & 6B & & 87.0 & 86.9 & 6.83 & 65.2 & 72.7 & 14.7 & 70.3 & 81.1 & 9.47 \\
  NavFoM~\cite{navfom} & 7B & & 88.4 & 80.7 & -- & 62.0 & 67.9 & -- & -- & -- & -- \\
  TrackVLA{\scriptsize ++}~\cite{trackvlapp} & 7B & & 90.9 & 82.7 & 1.50 & 74.0 & 73.7 & 3.51 & 55.9 & 63.8 & 15.1 \\
  \midrule
  \multicolumn{12}{l}{\textit{Monocular methods}} \\
  \midrule
  \evtdashline
  \evtrl{PoliFormer$^{\dagger}$~\cite{poliformer}} & \evtrl{--} & \evtrl{$\checkmark$} & \evtrl{4.67} & \evtrl{15.5} & \evtrl{40.1} & \evtrl{2.62} & \evtrl{13.2} & \evtrl{44.5} & \evtrl{3.00} & \evtrl{15.4} & \evtrl{41.5} \\
  \evtrl{EVT~\cite{evtoffline2024}} & \evtrl{--} & \evtrl{$\checkmark$} & \evtrl{32.5} & \evtrl{49.9} & \evtrl{40.5} & \evtrl{15.7} & \evtrl{35.7} & \evtrl{53.3} & \evtrl{18.3} & \evtrl{21.0} & \evtrl{44.9} \\
  \evtrl{VLingNav~\cite{vlingnav}} & \evtrl{7B} & \evtrl{$\checkmark$} & \evtrl{88.4} & \evtrl{81.2} & \evtrl{2.07} & \evtrl{67.6} & \evtrl{73.5} & \evtrl{5.51} & \evtrl{--} & \evtrl{--} & \evtrl{--} \\
  \evtrl{LightNav-0~\cite{lightnav0}} & \evtrl{4B} & \evtrl{$\checkmark$} & \evtrl{91.7} & \evtrl{87.7} & \evtrl{1.87} & \evtrl{82.6} & \evtrl{80.1} & \evtrl{4.62} & \evtrl{--} & \evtrl{--} & \evtrl{--} \\
  \evtdashline
    
    IBVS$^{\dagger}$~\cite{ibvs} & -- & & 42.9 & 56.2 & 3.75 & 10.6 & 28.4 & 6.14 & 15.2 & 39.5 & \evtbest{4.90} \\
    Uni-NaVid~\cite{uninavid} & 7B & & 53.3 & 67.2 & 12.6 & 31.9 & 50.1 & 21.3 & 15.8 & 41.5 & 26.5 \\
    NavFoM~\cite{navfom} & 7B & & 85.0 & 80.5 & -- & 61.4 & 68.2 & -- & -- & -- & -- \\
    TrackVLA~\cite{trackvla} & 7B & & 85.1 & 78.6 & \evtsecond{1.65} & 57.6 & 63.2 & 5.80 & 50.2 & 63.7 & 17.1 \\
    TrackVLA{\scriptsize ++}~\cite{trackvlapp} & 7B & & 86.0 & 81.0 & 2.10 & 66.5 & 68.8 & \evtbest{4.71} & 51.2 & 63.4 & 15.9 \\
    Qwen-RobotNav~\cite{qwenrobotnav} & 4B & & 77.4 & 90.0 & 6.40 & -- & -- & -- & -- & -- & -- \\
    Qwen-RobotNav~\cite{qwenrobotnav} & 8B & & 78.6 & 89.7 & 5.70 & -- & -- & -- & -- & -- & -- \\
    ReferTrack~\cite{refertrack} & 4B & & \evtsecond{89.4} & 92.5  & \evtbest{1.60} & 73.3 &  81.8 & 7.60 & \evtbest{74.1} & 85.7 & \evtsecond{7.70} \\
  
  \midrule
  \rowcolor{evtOurs_08b}
   \textbf{LatentTrack (Ours)} & \evtbest{0.8B} &  &  87.6  &   \evtsecond{92.7} & 3.40 &  \evtsecond{76.2} & \evtsecond{87.4} & 7.50 & 65.8& \evtsecond{86.7} &11.2 \\
   \rowcolor{evtOurs}
  \textbf{LatentTrack (Ours)} & \evtbest{2B} &  & \evtbest{90.4} & \evtbest{93.2}&2.03 & \evtbest{82.0} &\evtbest{88.5} &\evtsecond{4.86} & \evtsecond{70.7}& \evtbest{88.1}& 9.64\\
  \bottomrule
 \end{tabularx}
\end{table*}

%% file: sections/experiments.tex
\section{Experiments}
\label{sec:experiments}
 \subsection{Experimental Setup}
\label{sec:gs-evaluation}

\paragraph{Implementation Details.}
We evaluate LatentTrack with 0.8B and 2B Qwen-3.5 VLM backbones~\cite{qwen35}, and  train LatentTrack for one epoch per stage.
We use AdamW with a $10^{-5}$ learning rate, $0.1$ weight decay, and cosine scheduling with $5\%$ warmup.
Both stages use an effective batch size of $288$.
Following Qwen-RobotNav's history encoding scheme~\cite{qwenrobotnav}, we encode up to $64$ historical frames with a nominal budget of $1024$ visual tokens, alongside a $256\times256$ current frame.
We cache text semantic embeddings offline to accelerate training.
Further training details are provided in the Appendix.

\paragraph{Benchmarks.}
We evaluate two benchmarks:
indoor EVT-Bench~\cite{trackvla} (STT, DT, AT) and outdoor LaT-Bench (STT and DT; Sec.~\ref{sec:gs-data}).
LaT-Bench data and derived annotations are excluded from training.
We report success rate (SR), tracking rate (TR), and target collision rate (CR).
 
\paragraph{Baselines.}
For EVT-Bench, we use published results for monocular and multi-view methods, distinguishing RL and non-RL training.
For LaT-Bench, we evaluate the publicly released checkpoints of Uni-NaVid~\cite{uninavid}, OpenTrackVLA~\cite{omtrackvla2025}, ReferTrack~\cite{refertrack}, and LightNav-0~\cite{lightnav0}.

\input{tables/lat_bench}

\subsection{Benchmark Results}
\label{sec:benchmark-results}

\paragraph{Results on EVT-Bench.}

On indoor EVT-Bench (Table~\ref{tab:evt-main-results}), the 2B LatentTrack variant achieves SOTA TR, reaching 93.2\%, 88.5\%, and 88.1\% on STT, DT, and AT, respectively.
Among the compared monocular methods trained without RL, it also achieves SOTA SR on STT and DT.
Compared with 4B ReferTrack, the 2B variant improves SR and TR by 1.0\% and 0.7\% on STT, and by 8.7\% and 6.7\% on DT, respectively.
The 0.8B variant reaches TRs of 92.7\%, 87.4\%, and 86.7\% on STT, DT, and AT, respectively.
It surpasses 4B ReferTrack in DT SR (76.2\% vs.\ 73.3\%) with one-fifth the parameters.
The strong DT performance at both model sizes demonstrates the effectiveness of the structured latent CoT chain in combining scene context, target history, and tracking state to guide trajectory prediction under pedestrian interference.

\paragraph{Results on LaT-Bench.}

In zero-shot evaluation on outdoor LaT-Bench (Table~\ref{tab:lat-bench-results}), the 2B variant achieves the SOTA SR on STT and DT and surpasses all baselines in TR.
Compared with RL-trained 4B LightNav-0, the 2B variant improves SR and TR by 5.3\% and 7.2\% on STT and by 10.4\% and 13.9\% on DT.
The 0.8B variant outperforms 4B ReferTrack on both STT and DT.
These results show that LatentTrack generalizes zero-shot to unseen 3DGS outdoor scenes.
%
\input{tables/ablation}
\subsection{Ablation Studies}
\label{sec:experiment-ablations}

Using the 2B variant, we ablate latent roles, the continuous-input adapter, training strategy, and history length on EVT-Bench DT, as shown in Table~\ref{tab:latenttrack-ablations}.
Adding each role latent improves SR.
The full S-H-P-A chain achieves the best SR  and  CR , improving SR by 2.7\% and reducing CR by 1.4\% over direct prediction (w/o S-H-P-A).
Using adapter $A_\psi$ improves SR by 4.0\%, suggesting that it better matches VLM outputs to the input embedding distribution for feedback.
Stage~I establishes the latent read/write interface, improving SR   by 1.7\%  and reducing CR by 0.8\% over Stage~II alone.
With fixed token budget, the 64-frame setting performs best, raising SR and lowering CR by 0.8\% each over 32 frames.
At 96 frames, fewer tokens per frame reduce visual detail, lowering SR to 77.6\% and raising CR to 7.7\%.
 
\subsection{Qualitative Analysis}
\label{sec:experiment-qualitative}
\input{figures/tex/model_infer_real}
\input{figures/tex/model_inference}

\paragraph{Real-World Tracking under Distractors.}
We deploy LatentTrack zero-shot on a quadruped robot for outdoor language-conditioned person following without teleoperation.
Figure~\ref{fig:real-world-tracking} shows four successive moments from two synchronized third-person views and the robot's camera.
At $t_1$, the robot follows the target in a green top and light-colored trousers.
It pauses at $t_2$ and $t_3$ as crossing distractors occlude the target.
At $t_4$, it resumes following when the target reappears.
This sequence shows recovery from occlusion without switching targets.
These zero-shot results highlight LatentTrack's real-world generalization, consistent with its strong performance on outdoor LaT-Bench.

\paragraph{Text Reconstruction from Online Tracking Latents.}
LatentTrack generates four role latents during tracking inference.
Figure~\ref{fig:online-inference} shows their text readouts, reconstructed through the model's learned latent-reading interface.
We trim only trailing repetitions caused by limited stop-token supervision, without other edits.
The readouts match the current frame: a narrow hallway, a partly occluded gray-suited target, and a foreground distractor.
They link scene and motion history to target identification and continued following.
These coherent readouts illustrate the effectiveness of structured latents in organizing tracking cues for trajectory prediction.
Navigation predicts trajectories directly from the latent chain without text reconstruction, avoiding the token-by-token decoding overhead of explicit CoT.

%% file: tables/lat_bench.tex
\begin{table}[!t]
 \centering
 \setlength{\belowcaptionskip}{8pt}
 \caption{\textbf{Zero-shot results on LaT-Bench (\%).}
 Boldface and underlining denote the best and second-best.}
 \label{tab:lat-bench-results}

 \definecolor{latOurs}{HTML}{EAD8CA}
 \definecolor{evtOurs_08b}{HTML}{F5ECE5}
 \newcommand{\latbest}[1]{\textbf{#1}}
 \newcommand{\latsecond}[1]{\underline{#1}}
 \footnotesize
 \setlength{\tabcolsep}{1.5pt}
 \renewcommand{\arraystretch}{1.05}

 \begin{tabularx}{\columnwidth}{l>{\raggedleft\arraybackslash}X*{7}{>{\centering\arraybackslash}X}}
  \toprule
  \multirow{2}{*}{\textbf{Method}} & \multirow{2}{*}{\textbf{Size}} & \multirow{2}{*}{\textbf{RL}} & \multicolumn{3}{c}{\textbf{STT}} & \multicolumn{3}{c}{\textbf{DT}} \\
  \cmidrule(lr){4-6}\cmidrule(lr){7-9}
   & & & $\mathrm{SR}\,{\uparrow}$ & $\mathrm{TR}\,{\uparrow}$ & $\mathrm{CR}\,{\downarrow}$ & $\mathrm{SR}\,{\uparrow}$ & $\mathrm{TR}\,{\uparrow}$ & $\mathrm{CR}\,{\downarrow}$ \\
  \midrule
  Uni-NaVid~\cite{uninavid} & 7B & & 3.00 & 15.8 & 58.0 & 2.20 & 13.8 & 51.3 \\
  OpenTrackVLA~\cite{omtrackvla2025} & 0.6B & & 36.2 & 44.9 & 8.10 & 10.6 & 22.7 & 5.40 \\
  ReferTrack~\cite{refertrack} & 4B & & 55.4 & 61.8 & 5.80 & 51.3 & 53.2 & 4.30 \\
  LightNav-0~\cite{lightnav0} & 4B & $\checkmark$ & \latsecond{81.8} & 83.9  & \latbest{0.50} & \latsecond{61.1} & 59.1 & \latbest{0.50} \\
  \midrule
  \rowcolor{evtOurs_08b}
  \textbf{LatentTrack (Ours)} & \textbf{0.8B} & &  67.7 &  \latbest{96.0} & 2.90 &  53.6  &  \latbest{86.9} &  \latsecond{1.80} \\
  \rowcolor{latOurs}
  \textbf{LatentTrack (Ours)} & \textbf{2B} & & \latbest{87.1} & \latsecond{91.1} & \latsecond{2.30} & \latbest{71.5} & \latsecond{73.0} & 2.00 \\
  \bottomrule
 \end{tabularx}
 
\end{table}

%% file: tables/ablation.tex

\begin{table}[t]
 \centering
 \caption{\textbf{Ablation results on EVT-Bench DT (\%).}}

 \label{tab:latenttrack-ablations}
 \small

 \definecolor{ablationOurs}{HTML}{EAD8CA}
 \newcommand{\ablationbest}[1]{\textbf{#1}}
 \newcommand{\ablationsecond}[1]{\underline{#1}}
 \definecolor{ablationBetter}{RGB}{0,110,60}
 \definecolor{ablationWorse}{RGB}{185,40,45}
 \newcommand{\ablationdelta}[2]{\,{\scriptsize\textcolor{#1}{\ensuremath{(#2)}}}}
 \setlength{\tabcolsep}{4pt}

 \begin{tabularx}{0.85\columnwidth}{Xccc}
  \toprule
  Configuration & SR$\uparrow$ & TR$\uparrow$ & CR$\downarrow$ \\
  \midrule
  \rowcolor{ablationOurs}
  LatentTrack (2B, full) & 82.0 & 88.5 & 4.9 \\
  \midrule
  \multicolumn{4}{@{}l}{\textit{Latent roles}} \\
  ~~~~w/o S-H-P-A   & 79.3\ablationdelta{ablationWorse}{-2.7} & 88.2\ablationdelta{ablationWorse}{-0.3} & 6.3\ablationdelta{ablationWorse}{+1.4} \\
  ~~~~w/o S-H-P   & 79.4\ablationdelta{ablationWorse}{-2.6} & 88.5\ablationdelta{gray}{+0.0} & 7.2\ablationdelta{ablationWorse}{+2.3} \\
  ~~~~w/o S-H       & 80.1\ablationdelta{ablationWorse}{-1.9} & 88.9\ablationdelta{ablationBetter}{+0.4} & 7.1\ablationdelta{ablationWorse}{+2.2} \\
  ~~~~w/o S         & 81.1\ablationdelta{ablationWorse}{-0.9} & 88.8\ablationdelta{ablationBetter}{+0.3} & 5.7\ablationdelta{ablationWorse}{+0.8} \\
  \midrule
  \multicolumn{4}{@{}l}{\textit{Continuous-input adapter}} \\
  ~~~~w/o $A_\psi$ & 78.0\ablationdelta{ablationWorse}{-4.0} & 88.0\ablationdelta{ablationWorse}{-0.5} & 8.2\ablationdelta{ablationWorse}{+3.3} \\
  \midrule
  \multicolumn{4}{@{}l}{\textit{Training strategy}} \\
  ~~~~w/o Stage~I & 80.3\ablationdelta{ablationWorse}{-1.7} & 88.9\ablationdelta{ablationBetter}{+0.4} & 5.7\ablationdelta{ablationWorse}{+0.8} \\
  \midrule
  \multicolumn{4}{@{}l}{\textit{History length}} \\
  ~~~~32 frames & 81.2\ablationdelta{ablationWorse}{-0.8} & 88.3\ablationdelta{ablationWorse}{-0.2} & 5.7\ablationdelta{ablationWorse}{+0.8} \\
  ~~~~96 frames & 77.6\ablationdelta{ablationWorse}{-4.4} & 88.1\ablationdelta{ablationWorse}{-0.4} & 7.7\ablationdelta{ablationWorse}{+2.8} \\
  \bottomrule
 \end{tabularx}

\end{table}

%% file: figures/tex/model_infer_real.tex
\begin{figure}[t]
 \centering
 \includegraphics[width=\columnwidth]{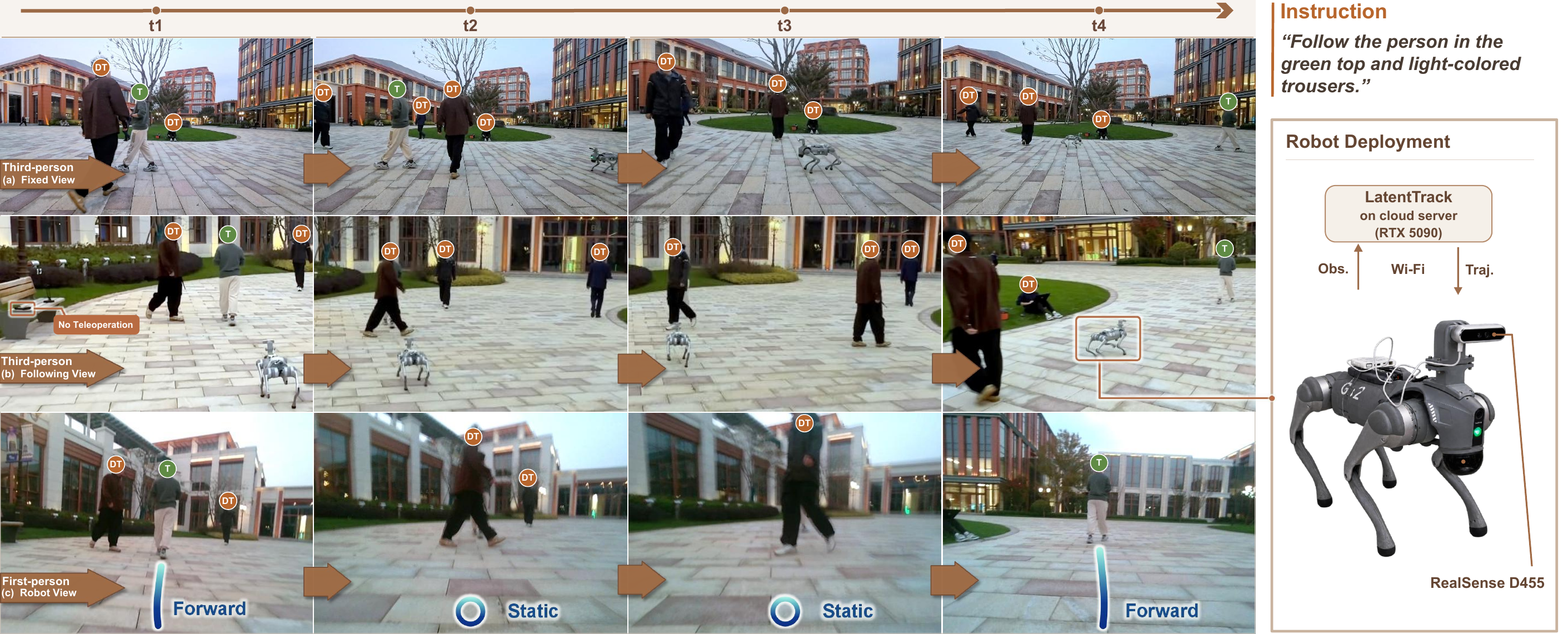}
 \caption{\textbf{Real-world tracking under occlusion.}
 Views are synchronized by column; right: robot. T/DT: target/distractors.}
 \label{fig:real-world-tracking}
\end{figure}

%% file: figures/tex/model_inference.tex
\begin{figure}[t]
 \centering
 \includegraphics[width=\columnwidth]{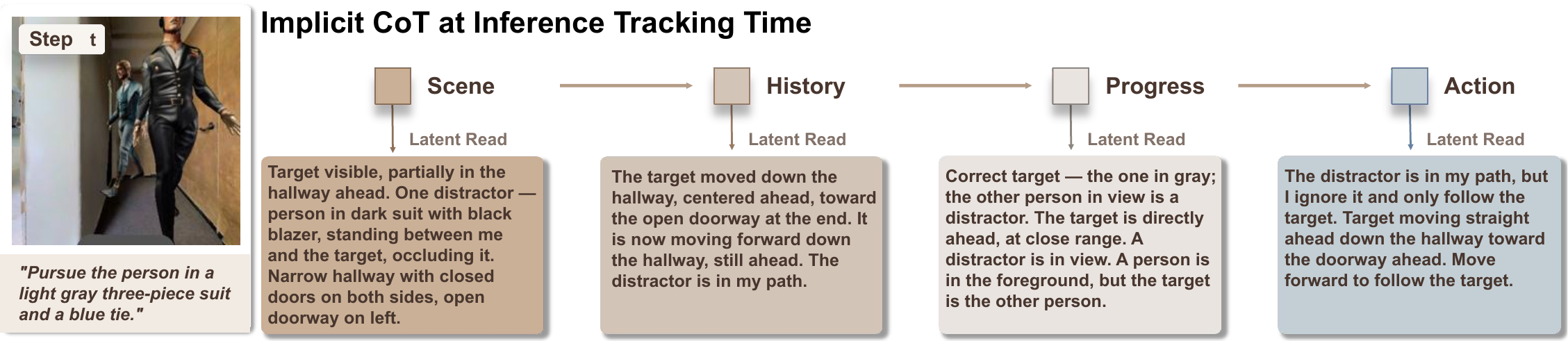}
 \caption{\textbf{Latent readouts during tracking navigation.}
 Using its learned latent-reading interface, LatentTrack reconstructs text from the four role latents generated during tracking inference.}
 \label{fig:online-inference}
\end{figure}

%% file: sections/conclusion.tex
\section{Conclusion}
\label{sec:conclusion}

We presented LatentTrack, a structured latent CoT framework that predicts and feeds back four role-specific latents to generate trajectories without intermediate text decoding.
Two-stage training learns a latent read/write interface before jointly optimizing semantic alignment and trajectory prediction.
We also introduced LaT-Bench, a high-fidelity outdoor benchmark built with 3DGS for single-target and distracted tracking.
With a 2B VLM and monocular observations, LatentTrack achieves the SOTA TR on all EVT-Bench tasks and the SOTA SR on both LaT-Bench tasks, where it also surpasses all baselines in TR.
Even at 0.8B, LatentTrack also surpasses several baselines at least $5\times$ its size.
Our latent CoT guides trajectory prediction and even supports zero-shot transfer to unseen outdoor scenes.

%% file: sections/llm_usage.tex
\section*{LLM Usage Statement}
We used LLM to assist with grammar checking and language polishing of the manuscript.
We also used Qwen3-VL-32B-Instruct to generate chain-of-thought annotations for the tracking data.
The authors determined the research questions, designed the core methodology and experiments, interpreted the results, and drew the final conclusions.

%% file: sections/appendix.tex
{%
  \centering
  {\LARGE\bfseries CR-LatentTrack: Structured Latent Reasoning for\\
    Embodied Visual Tracking\par}
  \vspace{0.6em}
  {\Large Supplementary Material\par}
  \vspace{1em}
}

\begingroup
\raggedbottom
\renewcommand{\topfraction}{0.9}
\renewcommand{\textfraction}{0.05}
\renewcommand{\floatpagefraction}{0.65}
\renewcommand{\dbltopfraction}{0.9}
\renewcommand{\dblfloatpagefraction}{0.65}
\setcounter{topnumber}{3}
\setcounter{totalnumber}{5}
\setcounter{dbltopnumber}{3}
\makeatletter
\setlength{\@fptop}{0pt}
\setlength{\@fpsep}{12pt}
\setlength{\@fpbot}{0pt plus 1fil}
\setlength{\@dblfptop}{0pt}
\setlength{\@dblfpsep}{12pt}
\setlength{\@dblfpbot}{0pt plus 1fil}
\makeatother

\startcontents[appendix]
\begingroup
 
\let\appendixnumberline\numberline
\renewcommand{\numberline}[1]{\appendixnumberline{#1.}}
\let\appendixcontentsline\contentsline
\renewcommand{\contentsline}[4]{%
  \def\appendixentry{#2}%
  \patchcmd{\appendixentry}{\hskip -1em.}{}{}{}%
  \appendixcontentsline{#1}{\appendixentry}{#3}{#4}%
}
\printcontents[appendix]{}{1}[3]{}
\endgroup

\input{sections/appendix/implementation}

\input{sections/appendix/tracking_data}
\input{sections/appendix/cot_annotation}
\input{sections/appendix/person_centric_vqa}

\input{figures/appendix/tex/gs_avatar}

\input{sections/appendix/lat_bench}

\input{sections/appendix/evt_bench}

\input{sections/appendix/real_world_experiments}

\stopcontents[appendix]

\clearpage
\endgroup

%% file: sections/appendix/implementation.tex
\FloatBarrier
\section{Implementation Details}
\label{sec:appendix_implementation}

\subsection{Model and Training Configuration}
\label{sec:appendix_model_training}

LatentTrack uses Qwen-3.5 (0.8B / 2B)~\cite{qwen35} as its vision-language model (VLM) backbone.
For latent reading and writing, a frozen Qwen3-Embedding-4B encoder~\cite{qwen3embedding} precomputes $2560$-dimensional text embeddings.
It encodes individual chain-of-thought (CoT) role texts and separate question and answer texts from visual question answering (VQA) data.
A two-layer MLP projector $P_\phi$ maps these embeddings to text-derived latents, which serve as inputs for reading or targets for writing.
Latents derived from CoT texts also serve as role-specific alignment targets for the navigation chain in Stage~II.
The latent input adapter $A_\psi$ is a two-layer residual MLP with GELU activation. It maps VLM hidden states to predicted latents for feedback.
The trajectory head $g_\eta$ is an MLP with two residual blocks. It uses the hidden state produced after the VLM processes the final role latent to predict an $8\times4$ trajectory representation.

In both stages, we fine-tune the VLM's language decoder and freeze the visual encoder and merger, token embeddings, and language modeling head.
Stage~I also trains the text projector $P_\phi$ and latent input adapter $A_\psi$.
Stage~II freezes $P_\phi$ and jointly trains $A_\psi$ and the trajectory head $g_\eta$.

We train LatentTrack for one epoch per stage.
Both stages use BF16, FlashAttention, and DeepSpeed ZeRO-2 with an effective batch size of $288$.
Fused AdamW uses a $10^{-5}$ learning rate and $0.1$ weight decay.

\subsection{Frame Selection and Resizing}
\label{sec:visual-input-preparation}

\paragraph{History Sampling.}
The model receives a chronological sequence of RGB frames from a single forward-facing camera, ending with the current frame.
During training, we sample the total frame count uniformly from a preset range when enough frames are available.
At inference, we use up to $64$ frames in total, with one current frame and up to $63$ from the history.

For single-target tracking (STT) and distracted tracking (DT) training, we use memory-curve sampling to select recent frames more densely than older ones.
Our frame sampling during ambiguity tracking (AT) training and during inference on all navigation tasks draws on LightNav-0's SlowFast strategy~\cite{lightnav0}.
SlowFast retains the current and earliest frames.
It samples the remaining frames densely in recent history and uniformly within each of the middle and distant intervals.

\paragraph{Visual Token Allocation.}
Following Qwen-RobotNav~\cite{qwenrobotnav}, we split a nominal budget of $1024$ visual tokens evenly across selected history frames.
We resize each frame to fit its share.
History frames are resized to at most $256\times256$.
The current frame is fixed at $256\times256$, with its visual tokens counted separately.

%% file: sections/appendix/tracking_data.tex
\section{Tracking Data Collection and Statistics}
\label{sec:appendix_tracking_data}
\label{sec:appendix_data}

\subsection{Training Data Generation and Filtering}
\label{sec:appendix_evt_data}
Training episodes follow the EVT-Bench~\cite{trackvla} task definitions for STT, DT, and AT.
We develop an automated procedure to generate and filter episode configurations for all three tasks, then collect tracking trajectories in Habitat~3.0~\cite{habitat3}.
Candidate configurations vary in initial robot and pedestrian poses, pedestrian paths, and interactions.
We screen these configurations for traversability and spatial coverage to retain diverse starting positions and person-following routes.

DT extends STT with independently moving distractors.
In AT, the target and distractors share the same appearance, and the initial observation serves as the identity reference. We construct close encounters and interactions to train the model to maintain the target identity across frames.

\subsection{Collection Scale and Training Usage}
\label{sec:collected_tracking_pool}

We collect approximately $91.1$k tracking episodes totaling $16.1$M observation frames.
Each episode records the full tracking trajectory from the robot's starting position to the end of the run.
Table~\ref{tab:appendix_tracking_pool} gives the episode and frame counts for each task.
Figure~\ref{fig:appendix_tracking_composition} shows the distribution of tasks and motion categories.
Figure~\ref{fig:instruction_wordcloud} visualizes common words in the tracking instructions.
For Stage~II, we sample $8$M navigation training examples from the collected data, with $2$M for STT, $4$M for DT, and $2$M for AT.

\input{tables/appendix/tracking_pool}

\begin{figure}[t]
  \centering
  \begin{minipage}[t]{0.49\linewidth}
    \vspace{0pt}
    \centering
    \input{figures/appendix/tex/tracking_composition}
  \end{minipage}\hfill
  \begin{minipage}[t]{0.49\linewidth}
    \vspace{0pt}
    \centering
    \input{figures/appendix/tex/instruction_wordcloud}
  \end{minipage}
\end{figure}

%% file: tables/appendix/tracking_pool.tex

\begin{table}[t]
\centering
\caption{\textbf{Tracking data collection by task.} Each episode records one complete tracking trajectory.}
\label{tab:appendix_tracking_pool}
\small

\begin{tabular*}{0.85\columnwidth}{@{\extracolsep{\fill}}lcc@{}}
\toprule
\textbf{Task} & \textbf{Episodes (k)} & \textbf{Frames (M)} \\
\midrule
STT & 36.6 & 4.1 \\
DT  & 23.1 & 4.8 \\
AT  & 31.4 & 7.2 \\
\midrule
\textbf{Total} & \textbf{91.1} & \textbf{16.1} \\
\bottomrule
\end{tabular*}
\end{table}

%% file: figures/appendix/tex/tracking_composition.tex
\includegraphics[width=\linewidth]{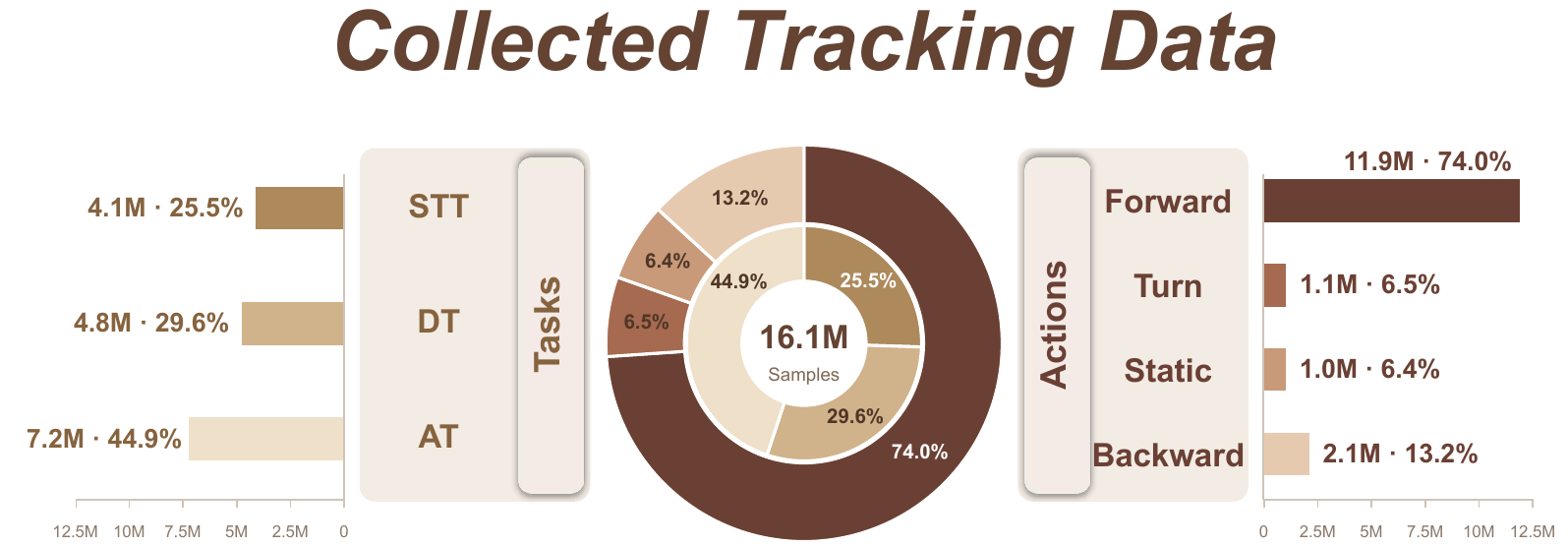}
\caption{\textbf{Frame distributions by task (inner ring) and action category (outer ring).}}
\label{fig:appendix_tracking_composition}

%% file: figures/appendix/tex/instruction_wordcloud.tex
\includegraphics[width=\linewidth]{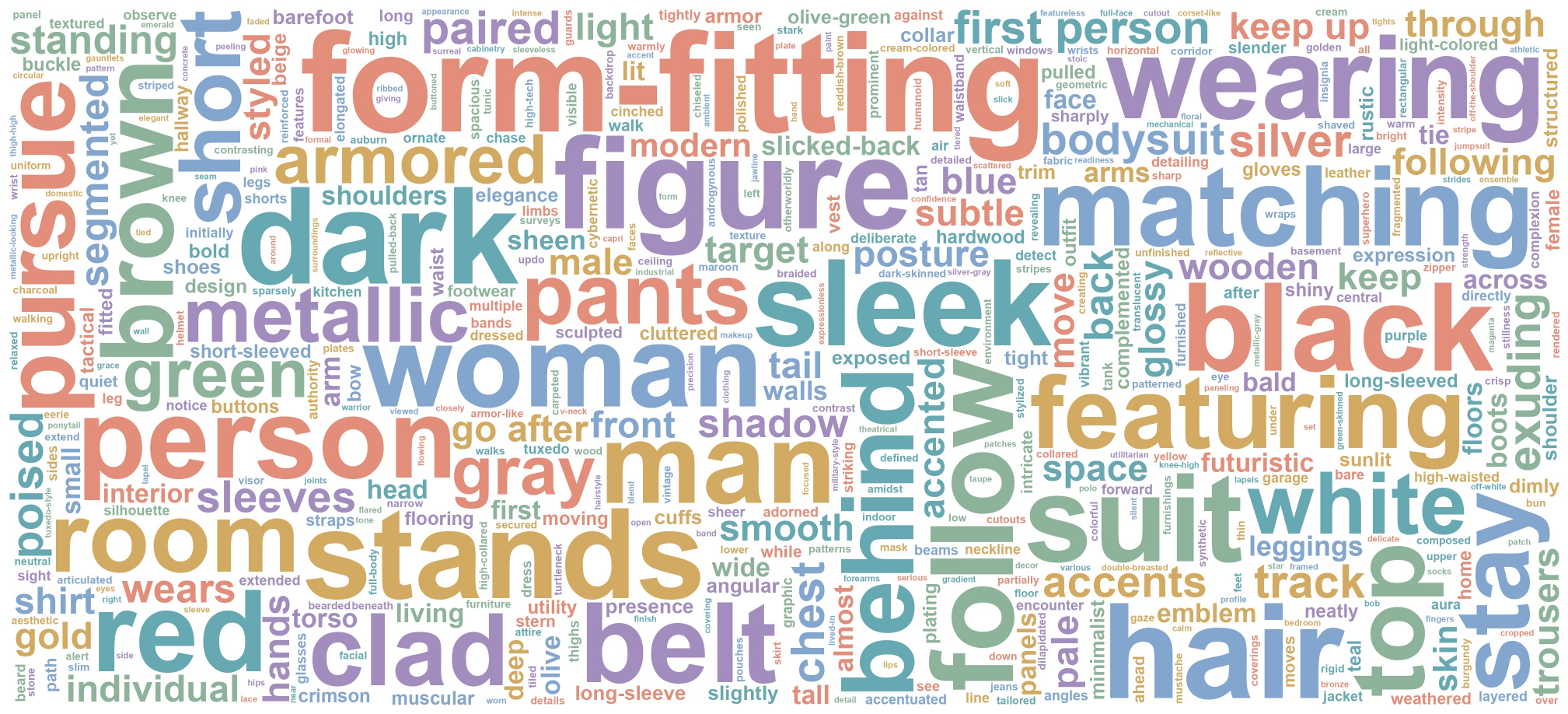}
\caption{\textbf{Word cloud of tracking instructions.}}
\label{fig:instruction_wordcloud}

%% file: sections/appendix/cot_annotation.tex
\section{Structured CoT Annotation}
\label{sec:appendix_cot}
\label{sec:cot-annotation-details}
We use Qwen3-VL-32B-Instruct~\cite{qwen3vl} to draft frame-level CoT annotations for tracking episodes.
We describe how we maintain temporal context, ground descriptions in recorded states, and check annotation consistency.

\paragraph{Temporal Context.}
The target instruction remains fixed within each episode. We maintain an episode-specific history summary using the current and recent frames.
The update depends on the target's visibility history.
\begin{itemize}
    \item \textbf{Initial search.} Before the first sighting of the target, the summary describes the current search state.
    \item \textbf{Target loss.} The summary retains the target's last visible motion cues and scene landmarks for subsequent search.
    \item \textbf{Target reappearance.} We clear the search-period history and rebuild the summary from the current observation.
\end{itemize}
We carry forward only summaries from annotations that pass the consistency checks for use in subsequent frames. Otherwise, we retain the previous valid summary, except when it has been cleared on target reappearance.

\paragraph{State-Grounded Descriptions.}
When the target is visible, we compute its relative bearing and horizontal distance from the target and robot poses.
We map the magnitude $a$ of the relative bearing angle to the following descriptions.
\begin{itemize}
    \item $a\leq15^{\circ}$: {\small\texttt{directly ahead}}
    \item $15^{\circ}<a\leq40^{\circ}$: {\small\texttt{slightly to my \{side\}}}
    \item $40^{\circ}<a\leq70^{\circ}$: {\small\texttt{well to my \{side\}}}
    \item $a>70^{\circ}$: {\small\texttt{directly to my \{side\}}}
\end{itemize}
We set {\small\texttt{side}} to {\small\texttt{left}} for positive bearing angles and to {\small\texttt{right}} otherwise.
The distance intervals $[0,1)$, $[1,3)$, $[3,6)$, and $[6,\infty)$\,m map to {\small\texttt{very close}}, {\small\texttt{at close range}}, {\small\texttt{at mid-range}}, and {\small\texttt{far off}}, respectively.

When the target is out of view, we carry forward the reference from the last frame in which it was visible.
We combine rule-based action sentences derived from expert trajectories and motion states with the VLM's analysis, aligning Action Reasoning with trajectory supervision.

\paragraph{Consistency Checks.}
We require all four CoT fields to be nonempty and flag clear inconsistencies in identity, visibility, or distance relative to the reference information.
For STT, we enforce a single-person constraint. For visually distinguishable people, we compare the VLM-reported target appearance with the reference description. We also cross-check the VLM-reported person count against its scene description for the same observed frame.
For AT, we use temporal context and cross-check which side of the image contains the target against a geometric reference.

%% file: sections/appendix/person_centric_vqa.tex
\FloatBarrier
\section{Person-Centric VQA Data}
\label{sec:appendix_vqa}
\label{sec:vqa-data-details}
\begingroup

We use Person-Centric VQA Data (PC-VQA) to provide auxiliary supervision in both stages of LatentTrack training.
The dataset pairs questions and answers with single images, sets of images, or short image sequences.
These tasks supervise appearance-based target identification among distractors and cross-view identity matching.
They also cover partial visibility and target reappearance.

\subsection{Data Sources and Synthesis}

We group images from person identification datasets by their existing identity labels.
A VLM generates shared appearance descriptions for different views of the same identity.
We remove low-quality images and near duplicates within each identity, then use the remaining views to synthesize scenes.

We select background images from object detection datasets, excluding any image with a \texttt{person} annotation.
To synthesize a scene, we crop and resize the background to $384\times384$, then resize person images while preserving aspect ratio and paste them at different locations.
Each person image retains its original background and forms an opaque rectangular layer. Overlapping layers create occlusions, and any portion outside the canvas is cropped.
We auto-generate QA pairs from source identity labels, shared appearance descriptions, and per-person positions and visibility in the composite.

\subsection{Task Design}
PC-VQA contains 9.7M question--answer pairs, split roughly evenly among single-image, multi-image, and short-sequence tasks.
Figure~5 in the main paper shows example inputs and question--answer pairs for each group.

\paragraph{Single-Image Tasks.}
The single-image subset comprises $12$ task types, including person description, counting, language grounding, identity comparison, and target-state assessment.
We vary target presence, distractors, and scene layout to create examples with absent targets, ambiguous descriptions, or partial visibility.
Some tasks specify the target by an appearance description or a reference box.
The model outputs a person description, a target box, or a short answer about the target's state, depending on the question.
For localization, the answer is a bounding box in pixel coordinates enclosing the visible portion of the target layer.

\paragraph{Multi-Image Tasks.}
The multi-image subset comprises $9$ task types, with $2$--$3$ images per example.
A bounding box in the reference image specifies the target, and some tasks provide an additional history image.
The current image can differ from the reference in background, viewpoint, person position, and visibility.
Using the reference and any available history, the model predicts a target bounding box in the current image, determines whether the target is present, or verifies a candidate against the reference identity.

\paragraph{Short-Sequence Tasks.}
The short-sequence subset comprises $6$ task types, with $2$--$6$ composite images per example in temporal order.
The sequences depict pedestrians crossing or moving apart and targets appearing or disappearing.
Using the designated reference frame and the image history, the model localizes the target in the final frame, assesses its presence, detects identity switches, or describes its motion.
These tasks supervise identity continuity and target-state assessment over time.
We derive motion descriptions from the target's image-plane displacement and changes in scale.

\endgroup

%% file: figures/appendix/tex/gs_avatar.tex
\begin{figure*}[t]
 \centering
 \includegraphics[width=\textwidth]{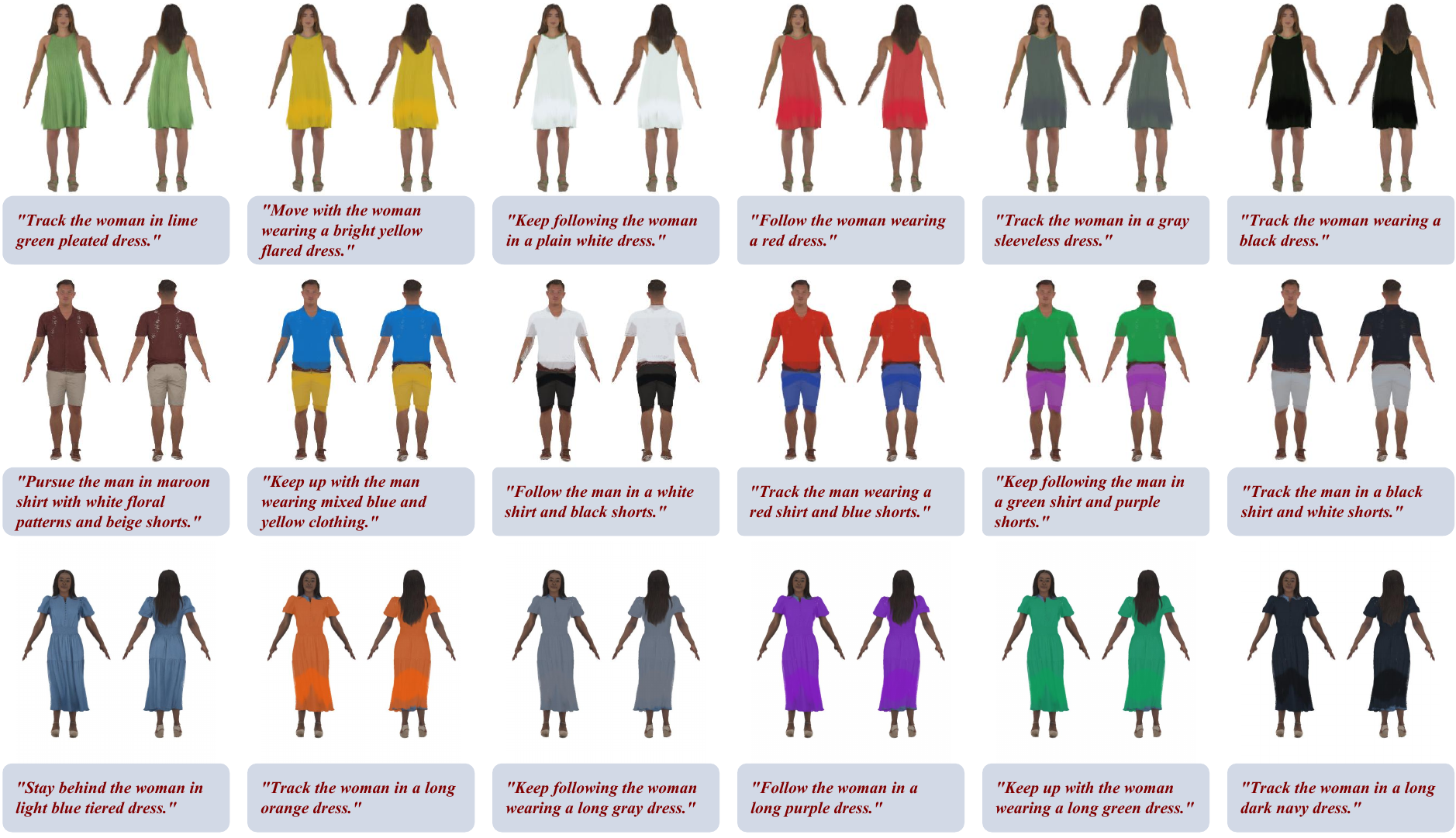}
 \caption{\textbf{Gaussian avatars and example instructions.}
 Each group pairs front and back views of base avatars and their clothing-color variants with corresponding person-following instructions.
 Recolored variants retain the base avatar's geometry and skeletal rig.}
 \label{fig:gs_avatar_variants}
\end{figure*}

%% file: sections/appendix/lat_bench.tex
\section{LaT-Bench}
\label{sec:appendix_latbench}
\label{sec:appendix_pannav_construction}
We describe LaT-Bench's avatar and motion assets, evaluation episodes, distractor trajectories, and metrics.

\subsection{Benchmark Resource Preparation}
\label{sec:gs-scene-details}

\paragraph{Avatar Appearances and Instructions.}
We create five clothing recolorings for each of the six base Gaussian avatars from Habitat-GS~\cite{habitatgs}, yielding 36 appearance configurations including the originals.
We edit only the colors in selected clothing regions, preserving avatar geometry and skeletal rigging so that all variants of a base avatar can reuse the same motion sequences.
For each appearance configuration, we use reference images to generate several short following instructions that identify the target by clothing, color, and other appearance cues.
Figure~\ref{fig:gs_avatar_variants} shows representative avatar appearances and their instructions.

\paragraph{Motion Generation.}
For each selected scene--avatar pair, we generate a human motion sequence.
The avatar's position, heading, and pace are adjusted to follow the planned path.
The avatar is also aligned vertically with the local ground.
Before evaluation, each adjusted sequence is checked for traversability, abnormal speeds, excessive stretching, and obstacle penetration.

\subsection{Evaluation Set and Initialization}
\label{sec:gs-spawn-details}

\paragraph{Evaluation Set.}
LaT-Bench spans 15 outdoor scenes and contains 793 single-target tracking (STT) episodes and 737 distracted tracking (DT) episodes, with 40 distinct instructions.
Each appearance configuration consists of a base avatar and a clothing color scheme, so different color variants of the same avatar count separately.
The evaluation set uses 8 target appearances and a disjoint set of 20 distractor appearances.
LatentTrack is trained without LaT-Bench data or annotations derived from it.

We obtain the 737 DT episodes by adding distractors to 737 of the STT episodes, yielding one corresponding DT episode for each eligible source STT episode.

\paragraph{Initial Poses.}
We place the robot on traversable ground near the target and check for obstacles and line of sight.
The initial horizontal distance to the target is in $[1.5,3.5]$\,m.
The initial heading may differ from the bearing to the target by up to $120^{\circ}$, so the target may start outside the field of view.
We fix the initial pose during episode construction and reuse it for both episodes in each STT--DT pair.

\subsection{Paired DT Construction}
\label{sec:gs-construction-details}

Each DT episode retains the target trajectory, instruction, initial robot pose, and duration of its STT counterpart.
We select candidate interaction windows along the target trajectory and plan crossing paths for the distractors.
After generating the motion, we adjust each distractor's start time, check how long it stays near the target, and validate inter-person spacing and body overlap throughout the episode.

\paragraph{Interaction Constraints.}
Let $\mathbf p_t$ and $\mathbf q_t$ denote the scene positions of the target and a candidate distractor at time $t$, and let $\pi_{xz}$ project a position onto the horizontal plane.
Over the interval where the two motion sequences overlap, we compute their horizontal separation $r_t$ and the height tolerance indicator $h_t$ as
\begin{align}
 r_t &= \lVert\pi_{xz}(\mathbf q_t-\mathbf p_t)\rVert_2,\\
  h_t &= \mathbf 1\!\left[|q_t^y-p_t^y|\leq\delta_y\right],
\end{align}
where $\delta_y=0.60$\,m.
We define the interaction indicator $I_t$ and the closer-range indicator $C_t$ as
\begin{equation}
 I_t=h_t\mathbf 1[r_t\leq r_I],\qquad
 C_t=h_t\mathbf 1[r_t\leq r_C],
\end{equation}
where the interaction radius is $r_I=1.40$\,m and the close-proximity threshold is $r_C=1.10$\,m.

To generate close crossings, we also check whether the distractor enters a rectangular region behind the target.
Let $\mathbf u_t=(u_t^x,u_t^z)$ denote the target's horizontal unit direction of motion and $\mathbf z_t=(z_t^x,z_t^z)=\pi_{xz}(\mathbf q_t-\mathbf p_t)$ the distractor's horizontal offset from the target.
The longitudinal offset is $b_t=\mathbf z_t^\top\mathbf u_t$, with negative values indicating positions behind the target.
The lateral distance is $c_t=|z_t^xu_t^z-z_t^zu_t^x|$.
We detect occupancy of the region as
\begin{equation}
 O_t=h_t\mathbf 1[-r_I\leq b_t\leq-r_S]
             \mathbf 1[c_t\leq w_O],
\end{equation}
where $r_S=0.65$\,m and $w_O=0.55$\,m, placing the region $0.65$--$1.40$\,m behind the target and extending it $0.55$\,m to either side.
We estimate the target's direction from its local trajectory displacement.
This condition creates opportunities for occlusion or identity confusion, with actual occlusion determined by the robot's viewpoint during evaluation.

Within the temporal overlap, $I_t=1$, $C_t=1$, and $O_t=1$ must hold continuously for at least $1.0$, $0.50$, and $0.25$\,s, respectively.
Among the times when $h_t=1$, the time of minimum horizontal separation must fall within $0.75$\,s of the planned interaction time.

\paragraph{Full-Timeline Validation.}
To cover the full episode, each distractor holds its initial position and pose before walking and its final position and pose afterward.
At every frame, we check the candidate against the target and all previously accepted distractors to detect potential geometric conflicts.
We require a horizontal separation of at least $r_S$ whenever the height difference is at most $\delta_y$, and a clearance of at least $0.02$\,m between skeletal capsules of different people.
We discard candidates that fail these checks.
During evaluation, the robot moves according to the model's actions, and we record its distance to the target and any collisions with it.

We add up to four valid distractors to each STT episode and create a paired DT episode if at least one candidate passes validation.
This yields 737 DT episodes. The other 56 STT episodes yield no valid distractors.
Table~\ref{tab:gs-distractor-counts} reports the distribution of distractor counts.

\input{tables/appendix/lat_bench_distractor_counts}

\subsection{Evaluation Protocol and Metrics}
\label{sec:gs-metric-details}

\paragraph{Simulation Settings.}
The simulator advances at $40$\,Hz and replays the precomputed avatar motions.
The robot follows the model's actions, with its motion constrained by the navigation mesh (NavMesh).
We convert translation and yaw commands to velocities by multiplying them by $2.5$\,m/s and $8$\,rad/s, respectively.
Rigid-body dynamics are disabled.
We aggregate STT and DT results over all 793 and 737 episodes, respectively.

\paragraph{Distance and Visibility.}
Let $d_{it}$ denote the horizontal distance from the robot to the target at scoring step $t$ of episode $i$, with the target position derived from its skeletal geometry.
To estimate visibility, we approximate the target with capsules, project sampled silhouette points into the image, and compute the area $A_{it}^{\mathrm{clip}}$ of their bounding box clipped to the image.
We combine this area with the unoccluded fraction $u_{it}$ to estimate the visible target area and determine whether it meets the scoring thresholds:
\begin{align}
 \widehat P_{it}&=\alpha A_{it}^{\mathrm{clip}}u_{it},\\
 V_{it}&=\mathbf 1[P_{\mathrm{lo}}<\widehat P_{it}<P_{\mathrm{hi}}].
\end{align}
The factor $\alpha=0.653$ converts the bounding-box area to an estimated person area in the image, and $u_{it}\in[0,1]$ is the fraction of tested points that remain unoccluded from the camera viewpoint.
We test rays from the camera to these points for intersections with other avatars' capsules and use the available scene point cloud to estimate occlusion by the environment.
We set $V_{it}=1$ only when the projection is valid and the estimated area lies within the specified bounds.

For image width $W$, height $H$, and horizontal field of view $\phi$, the area thresholds are
\begin{align}
 f&=\frac{W}{2\tan(\phi/2)},\\
 P_{\mathrm{lo}}&=3000\left(\frac{f}{540}\right)^2,\qquad
 P_{\mathrm{hi}}=0.3WH.
\end{align}
The reference camera has a focal length of $540$ pixels, corresponding to a $1080\times1080$ image and a $90^{\circ}$ horizontal field of view.
For other camera settings, the lower area bound scales with the square of the focal length in pixels.

\paragraph{Following and Termination.}
A scoring step counts as valid following when the target is visible and within $3$\,m:
\begin{equation}
 F_{it}=\mathbf 1[d_{it}\leq3]V_{it}.
\end{equation}
All distances in the equations are in meters, and scoring starts at $t=1$.
For a specified episode duration $T_i$ and a maximum of $H_{\max}$ evaluation steps, the planned horizon is $L_i=\min(H_{\max},\lfloor40T_i\rfloor)$.
The first $G=200$ steps ($5$\,s) form a grace period during which we record following and collisions and suspend increments to the target-loss counter.

We initialize the target-loss counter at $q_{i0}=0$ and update it as follows:
\begin{equation}
 q_{it}=\begin{cases}
 0, & F_{it}=1,\\
 q_{i,t-1}+1, & F_{it}=0,\ d_{it}>4,\ t>G,\\
 q_{i,t-1}, & \text{otherwise}.
 \end{cases}
\end{equation}
An episode terminates early if the counter exceeds 20 (target loss) or the distance drops below $0.5$\,m (target collision).
After the grace period, the counter increments when the distance exceeds $4$\,m and resets on a valid following step.
It holds its value on other steps, allowing nonconsecutive out-of-range steps to accumulate.
If neither termination condition is met, the episode runs to step $L_i$.

\paragraph{Metrics.}
Let $n_i\geq1$ be the number of recorded scoring steps in episode $i$, and let $E_i$ indicate completion without termination due to target loss or collision.
Success also requires that the target be visible and at a distance in $[0.75,3]$\,m at the final scoring step.
The collision indicator records whether the robot ever collides with the target:
\begin{align}
 S_i &= E_i V_{i,n_i}\mathbf 1[0.75\leq d_{i,n_i}\leq3],\\
 B_i &= \max_{1\leq t\leq n_i}\mathbf 1[d_{it}<0.5].
\end{align}
Over $N$ evaluation episodes, we compute the success rate (SR), tracking rate (TR), and collision rate (CR) as
\begin{align}
 \mathrm{SR} &= \frac{1}{N}\sum_{i=1}^{N} S_i,\\
 \mathrm{TR} &= \frac{\sum_{i=1}^{N}\sum_{t=1}^{n_i}F_{it}}
 {\sum_{i=1}^{N}\max(L_i,n_i)},\\
 \mathrm{CR} &= \frac{1}{N}\sum_{i=1}^{N} B_i.
\end{align}
The TR denominator includes planned steps that were not executed after early termination, preventing early termination from inflating the tracking rate.
CR is the fraction of episodes in which the robot collides with the target.

%% file: tables/appendix/lat_bench_distractor_counts.tex
\begin{table}[t]
 \centering
 \caption{\textbf{Distractor counts in LaT-Bench DT episodes.} Each episode also includes one target person.}
 \label{tab:gs-distractor-counts}
 \renewcommand{\arraystretch}{1.12}
 \setlength{\tabcolsep}{4pt}

 \begin{tabularx}{0.7\linewidth}{@{}l*{5}{>{\centering\arraybackslash}X}@{}}
  \toprule
  Distractors & 1 & 2 & 3 & 4 & \textbf{Total} \\
  \midrule
  Episodes & 108 & 266 & 279 & 84 & \textbf{737} \\
  \bottomrule
 \end{tabularx}
\end{table}

%% file: sections/appendix/evt_bench.tex
\input{tables/evt_reevaluation}

\section{Corrected EVT-Bench}
\label{sec:appendix_evt_evaluation}
\label{sec:appendix_evaluation}
\label{sec:appendix_experiments}

\subsection{Episode Configuration Alignment}
\label{sec:evt-protocol}
\label{sec:evt-reevaluation}

The EVT-Bench test set specifies a pedestrian configuration, a target semantic ID, and a following instruction for each episode.
The evaluation code released with TrackVLA~\cite{trackvla} reuses the first episode's pedestrian models and following instruction within each evaluation shard.
The target detector also retains the semantic ID it reads on its first call.
As a result, later episodes may run with settings that differ from their test entries.
In the main paper, we report LatentTrack's EVT-Bench results under this original protocol.

We introduce EVT-Bench-C (Corrected EVT-Bench) to correct episode initialization using the original test entries.
At each reset, the evaluator loads the specified target, distractors, and following instruction and updates the target semantic ID for visibility scoring.
We verify test-set coverage by matching results to entries using scene and episode IDs.

\input{figures/appendix/tex/real_world_outdoor_extended}

\subsection{Evaluation Results}

Table~\ref{tab:evt-reevaluation} compares LatentTrack with four open-source baselines on EVT-Bench-C.
We evaluate Uni-NaVid~\cite{uninavid}, OpenTrackVLA~\cite{omtrackvla2025}, LightNav-0~\cite{lightnav0}, and ReferTrack~\cite{refertrack} using their publicly released checkpoints.
We report success rate (SR), tracking rate (TR), and target collision rate (CR) for single-target tracking (STT), distracted tracking (DT), and ambiguity tracking (AT).

With supervised training, the 2B variant of LatentTrack achieves the best SR across all three tasks among non-RL methods.
It also achieves state-of-the-art TR on DT and AT.
Its SR exceeds that of 4B ReferTrack by $7.8\%$ on DT and $3.9\%$ on AT.
Relative to RL-trained 4B LightNav-0, the 2B variant gains $5.8\%$ and $2.1\%$ in TR on STT and DT, respectively, and $2.5\%$ in SR on STT.
The 0.8B variant also surpasses 4B ReferTrack in DT SR (74.6\% vs.\ 72.5\%).
The substantial gains on DT and AT highlight the robustness of LatentTrack's structured latent CoT to distractors and identity ambiguity.

\input{figures/appendix/tex/real_world_backward}

\input{figures/appendix/tex/real_world_indoor}

%% file: tables/evt_reevaluation.tex
\begin{figure*}[t]
 \begingroup
 \makeatletter
 \def\@captype{table}
 \makeatother
 \centering
 \caption{\textbf{Performance on EVT-Bench-C (\%).} Bold and underlining indicate the best and second-best results among methods trained without reinforcement learning (RL), respectively. Gray text denotes RL methods. }
 \label{tab:evt-reevaluation}
 \definecolor{evtOurs_08b}{HTML}{F5ECE5}
 \definecolor{evtReevalOurs}{HTML}{EAD8CA}
 \definecolor{evtReevalRL}{HTML}{666666}
 \newcommand{\evtreevalrl}[1]{\textcolor{evtReevalRL}{#1}}
 \footnotesize
 \setlength{\tabcolsep}{5pt}
 \begin{tabularx}{\textwidth}{l>{\raggedleft\arraybackslash}X*{10}{>{\centering\arraybackslash}X}}
  \toprule
  \multirow{2}{*}{\textbf{Method}} & \multirow{2}{*}{\textbf{Size}} & \multirow{2}{*}{\textbf{RL}} & \multicolumn{3}{c}{\textbf{STT}} & \multicolumn{3}{c}{\textbf{DT}} & \multicolumn{3}{c}{\textbf{AT}} \\
  \cmidrule(lr){4-6}\cmidrule(lr){7-9}\cmidrule(lr){10-12}
   & & & SR$\uparrow$ & TR$\uparrow$ & CR$\downarrow$ & SR$\uparrow$ & TR$\uparrow$ & CR$\downarrow$ & SR$\uparrow$ & TR$\uparrow$ & CR$\downarrow$ \\
  \midrule
  \evtreevalrl{LightNav-0~\cite{lightnav0}} & \evtreevalrl{4B} & \evtreevalrl{$\checkmark$} & \evtreevalrl{89.0} & \evtreevalrl{88.2} & \evtreevalrl{2.80} & \evtreevalrl{81.9} & \evtreevalrl{85.8} & \evtreevalrl{6.20} & \evtreevalrl{--} & \evtreevalrl{--} & \evtreevalrl{--} \\
  Uni-NaVid~\cite{uninavid} & 7B &  & 44.8 & 65.6 & 5.60 & 23.9 & 57.3 & 20.5 & 19.8 & 62.8 & 27.3 \\
  OpenTrackVLA~\cite{omtrackvla2025} & 0.6B &  & 77.9 & 84.8 & 2.80 & 42.4 & 67.8 & 9.50 & 59.2 & 79.4 & \textbf{6.30} \\
  ReferTrack~\cite{refertrack} & 4B &  & \underline{90.8} & \textbf{94.5} & \textbf{1.50} & 72.5 &86.4 &  \underline{7.50} & \underline{68.8} & \underline{87.2} & 9.50 \\
  \midrule
   \rowcolor{evtOurs_08b}
   \textbf{LatentTrack (Ours)} & \textbf{0.8B} &  & 88.3 & 93.0 & 3.8 &  \underline{74.6} &  \underline{86.6} &  10.6 & 68.5 & 87.1 & 10.7 \\
  \rowcolor{evtReevalOurs}
  \textbf{LatentTrack (Ours)} & \textbf{2B} &  & \textbf{91.5} & \underline{94.0} & \underline{2.21} &  \textbf{80.3} & \textbf{87.9} &  \textbf{7.10} & \textbf{72.7} & \textbf{88.3} & \underline{9.40} \\
  \bottomrule
 \end{tabularx}
\endgroup
\end{figure*}

%% file: figures/appendix/tex/real_world_outdoor_extended.tex
\begin{figure*}[t]
\centering
 \includegraphics[width=\textwidth]{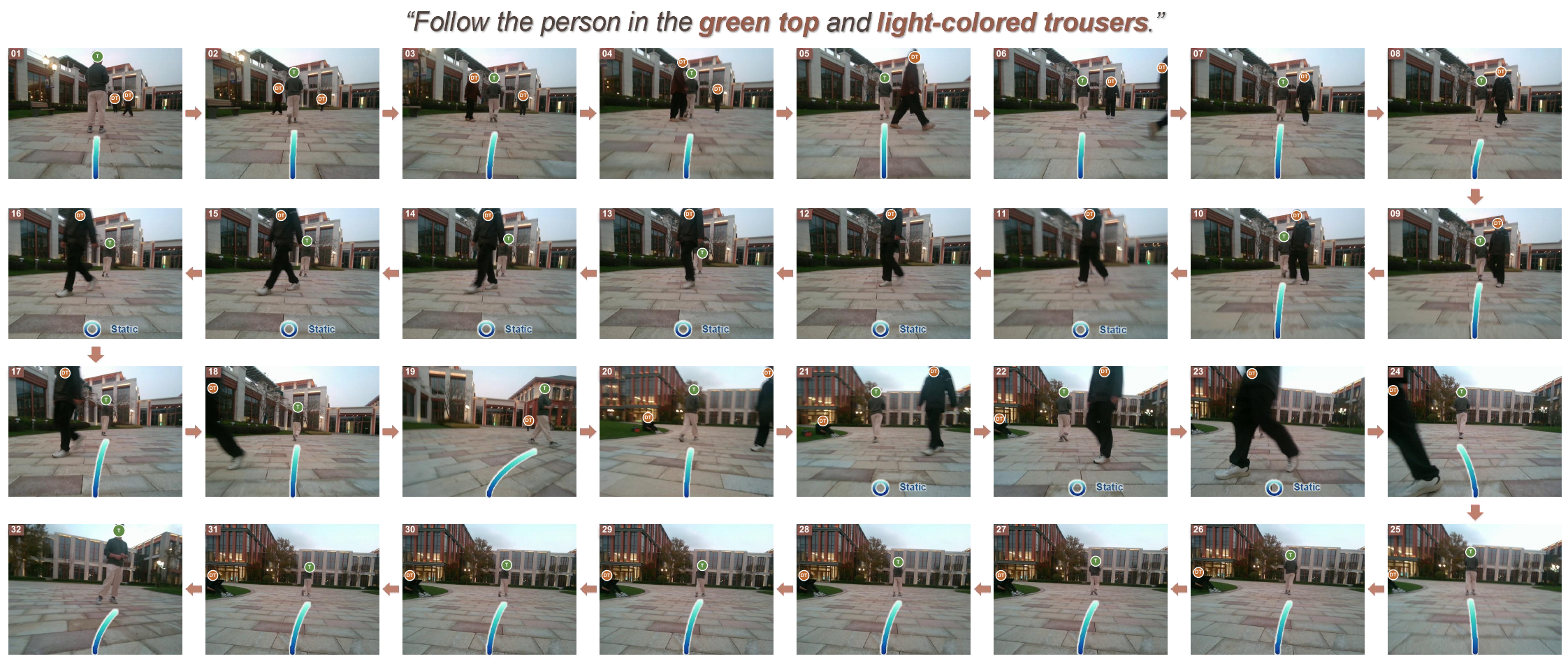}
\caption{\textbf{Outdoor person following with distractors.}
More closely spaced frames from the run in Fig.~7 of the main paper show the robot pausing and resuming following as distractors cross between it and the target.}
 \label{fig:real_world_outdoor_extended}
\end{figure*}

%% file: figures/appendix/tex/real_world_backward.tex
\begin{figure*}[t]
\centering
 \includegraphics[width=\textwidth]{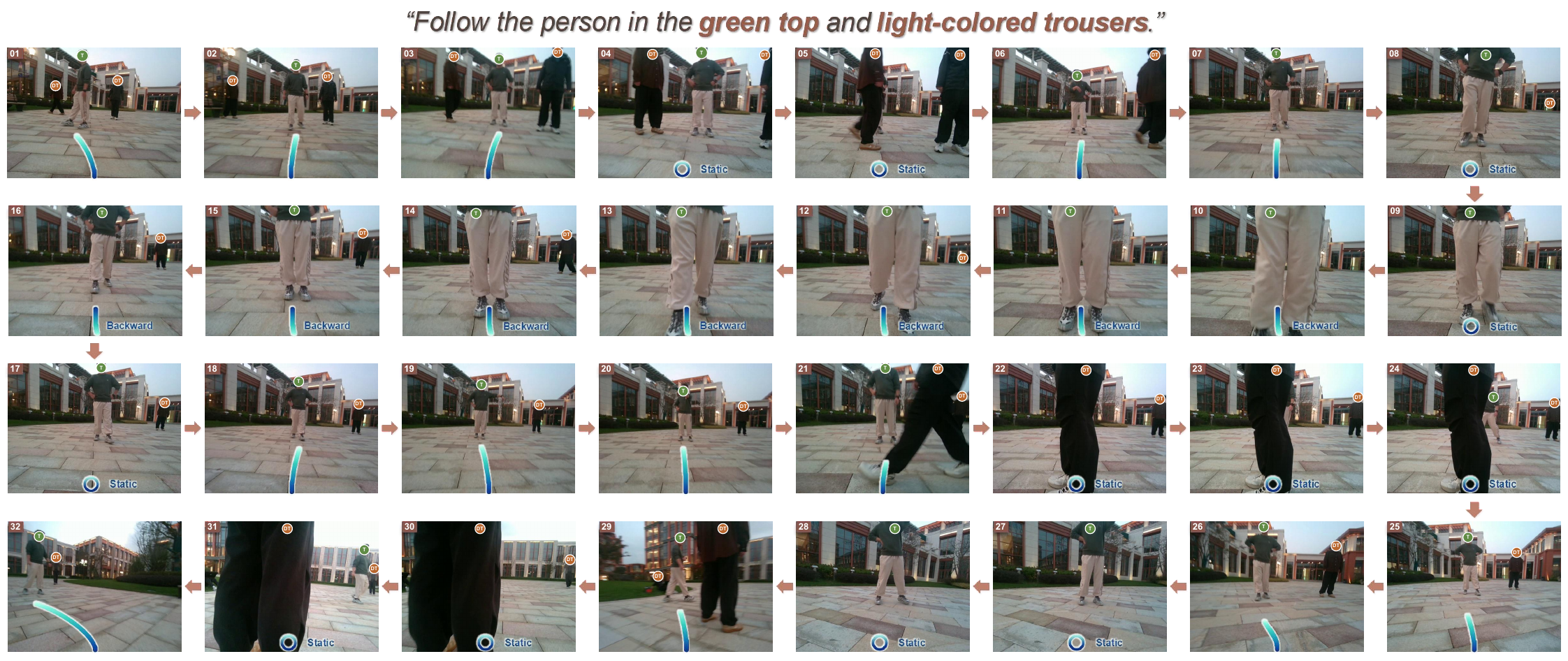}
 \caption{\textbf{Outdoor backward motion with distractors.}
 The robot pauses briefly and backs up in frames 10--16, keeping the target in view with distractors nearby.}
 \label{fig:real_world_backward}
\end{figure*}

%% file: figures/appendix/tex/real_world_indoor.tex
\begin{figure*}[t]
\centering
 \includegraphics[width=\textwidth]{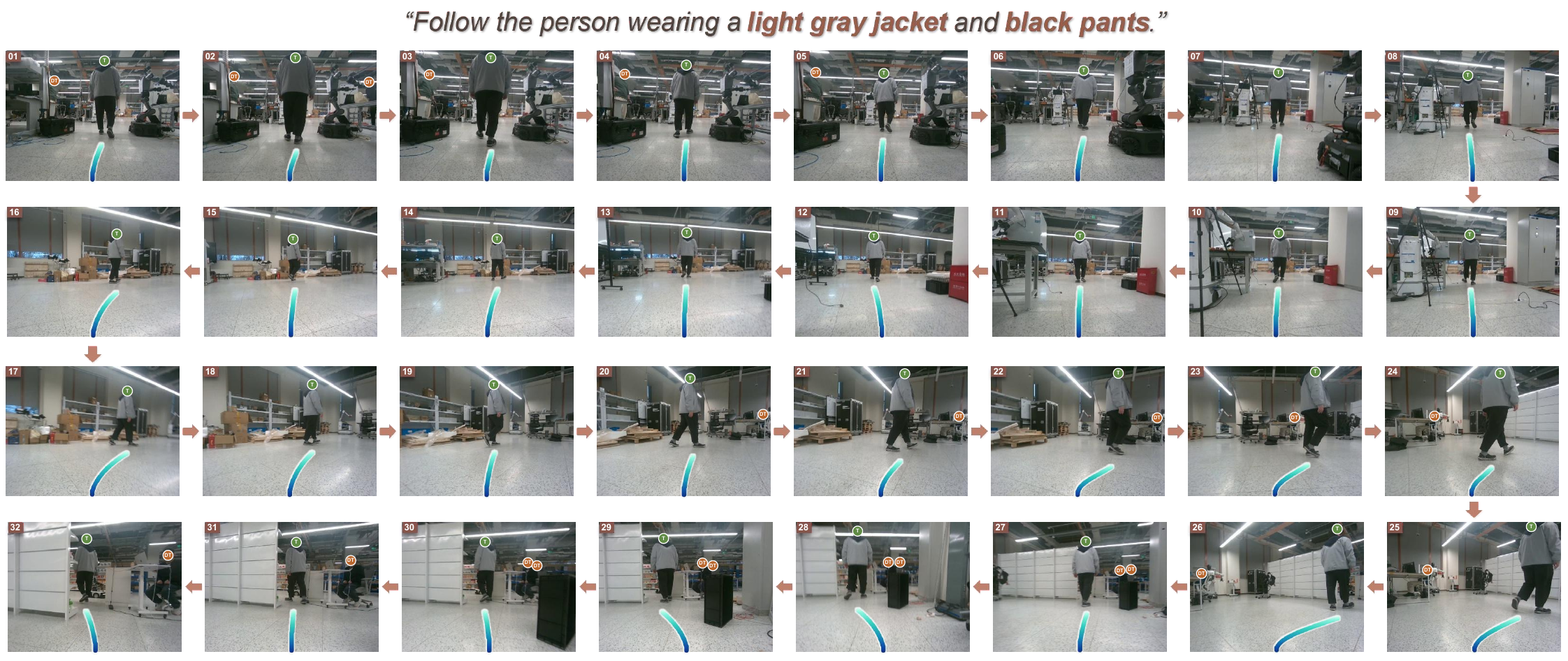}
 \caption{\textbf{Indoor person following with distractors.}
 The robot follows the target along a corridor and through successive turns as distractors enter view.}
 \label{fig:real_world_indoor}
\end{figure*}

%% file: sections/appendix/real_world_experiments.tex
\section{Additional Real-World Tracking Results}
\label{sec:appendix_real_world}

We present three real-world person-following sequences with distractors.
These include a denser sampling of the outdoor run in Fig.~7 of the main paper, backward motion in the same outdoor setting, and an indoor run.
All frames are captured by the robot's camera.
Numbers and arrows show the chronological order in the serpentine layout.
Green T marks the target, and orange DT marks distractors. 
All participants in real-world experiments consented to participate.

\subsection{Outdoor Person Following}
\label{sec:real_world_outdoor_extended}

\paragraph{Denser Sampling of the Outdoor Run.}
Figure~\ref{fig:real_world_outdoor_extended} shows robot-camera frames sampled at shorter intervals from the same outdoor run summarized in Fig.~7 of the main paper.
Several pedestrians cross between the robot and the target, who wears a green top and light-colored trousers.
The robot pauses during some close crossings or brief occlusions, then resumes following the target.

\paragraph{Backward Motion under Pedestrian Interference.}
\label{sec:real_world_backward}
Figure~\ref{fig:real_world_backward} shows a sequence in the same outdoor setting. The robot initially follows the target in a green top and light-colored trousers.
When the target approaches, the robot pauses briefly and then backs up in frames 10--16.
The target stays in view ahead of the robot throughout the maneuver, with distractors nearby.
The robot later pauses again as pedestrians cross nearby, then resumes motion.

\subsection{Indoor Person Following}
\label{sec:real_world_indoor}

In Fig.~\ref{fig:real_world_indoor}, the instruction specifies a target in a light gray jacket and black pants.
The robot follows the target along a corridor lined with desks, chairs, and equipment.
The robot continues to follow the target person through successive turns as other pedestrians enter the the camera's  view.